\pdfoutput=1
\documentclass[10pt,letterpaper]{article}

\usepackage[T1]{fontenc}
\usepackage[utf8]{inputenc}
\usepackage{lmodern}
\usepackage{microtype}
\usepackage[hmargin=0.75in,vmargin=0.72in]{geometry}
\usepackage{amsmath,amssymb}
\usepackage{graphicx}
\usepackage{booktabs}
\usepackage{array}
\usepackage{xcolor}
\usepackage{caption}
\usepackage{enumitem}
\usepackage{titlesec}
\usepackage{tikz}
\usepackage{pgfplots}
\pgfplotsset{compat=1.17}
\usepackage[numbers,sort&compress]{natbib}
\usepackage[colorlinks=true,linkcolor=cLink,citecolor=cLink,urlcolor=cLink]{hyperref}

\definecolor{cLink}{HTML}{1D4ED8}
\definecolor{cHuman}{HTML}{4B5563}
\definecolor{cLiveVideo}{HTML}{D97706}
\definecolor{cAgentSDK}{HTML}{2563EB}
\definecolor{cLocalVLM}{HTML}{059669}
\definecolor{cDecision}{HTML}{7C3AED}
\definecolor{cRealtime}{HTML}{DC2626}
\definecolor{mutedtext}{HTML}{6B7280}

\titleformat{\section}{\large\bfseries}{\thesection}{0.6em}{}
\titleformat{\subsection}{\normalsize\bfseries}{\thesubsection}{0.6em}{}
\titlespacing*{\section}{0pt}{1.5ex plus .2ex minus .2ex}{0.5ex}
\titlespacing*{\subsection}{0pt}{1.0ex plus .2ex minus .15ex}{0.35ex}

\setlist[itemize]{leftmargin=1.4em,itemsep=1.2pt,topsep=1.5pt}
\setlist[enumerate]{leftmargin=1.5em,itemsep=1.2pt,topsep=1.5pt}

\hypersetup{
  pdftitle={QuickGameBench: Benchmarking AI Systems That See, Think, and Act in Realtime},
  pdfauthor={Hui Kang Tong, Thinh Nguyen, Nguyen Anh Nhat, Vincent (Huy) Nguyen, Sahil Dua}
}

\begin{document}

\begin{center}
  {\LARGE\bfseries QuickGameBench: Benchmarking AI Systems That\\[2pt] See, Think, and Act in Realtime\par}
  \vspace{7pt}
  {\normalsize Hui Kang Tong$^{*}$,\quad Thinh Nguyen$^{*}$,\quad Nguyen Anh Nhat$^{*}$,\quad Vincent (Huy) Nguyen$^{*}$,\quad Sahil Dua$^{*}$\par}
  \vspace{4pt}
  {\small Project Page: \url{https://quickgamebench.com}\par}
\end{center}
\begingroup
\renewcommand{\thefootnote}{\fnsymbol{footnote}}%
\def\theHfootnote{equalcontrib}%
\footnotetext[1]{Equal contribution.}%
\endgroup
\vspace{2pt}

\begin{abstract}
\noindent Most AI benchmarks pause the environment while a model thinks, but real-world tasks such as robotics and live software run on a clock. We introduce QuickGameBench, a benchmark of 20 short browser games (at most one minute each) where humans and AI play through the same screen and controls without pausing. Across 18 AI systems (3 trials per game each) and a five-person human panel, a clear gap remains. Humans average 0.793 (clearing 72\% of runs), while the strongest AI system, OpenAI's live-video desktop agent Skydive (\texttt{GPT-6.1 Terra}), reaches 0.605 (31/60 trials cleared), nearly 34$\times$ higher than the same model inside a turn-based Codex harness (0.018). Every API and local-GPU harness scores at most 0.126, with fast local open models without reasoning (\texttt{Qwen4-35B-A3B} at 0.126) beating slower frontier APIs (\texttt{GPT-6.3 Astra} at 0.105). Inspecting gameplay replays shows that even live-video agents struggle with hand-eye coordination, recovering from mistakes, timed action holds, and anticipating moving targets. Online GRPO post-training improves open models on the games they train on, but a clean held-out split shows no transfer to unseen games.
\end{abstract}
\vspace{2pt}

\section{Introduction}
\label{sec:intro}

Most recent gains in large language models (LLMs) come from letting models spend more time reasoning before replying. That works well on math, coding, and static tool-use benchmarks where the environment pauses while the model thinks. In live settings, however, the environment keeps moving: a robot catching a ball or an agent clicking a moving target cannot pause for two seconds to finish a chain of thought.

Live environments test two capabilities that paused benchmarks miss. The first is \emph{reactiveness}: how useful an action is when it actually lands, not when the screen was captured. The second is coordinating fast, reactive control (System~1) with slower planning (System~2)~\citep{kahneman2011}. Frontier models have improved rapidly at System~2 reasoning, whereas humans on a fast task handle low-level reactions while updating a plan in the background.

Short browser games are a practical way to measure both. They run on a fixed clock, score outcomes automatically from internal state, require no physical hardware, and let humans and AI play through the same screen and controls. Unlike longer game benchmarks that run for 10 minutes to several hours per episode~\citep{zhang2025videogamebench,gga2026}, we cap every game at 60 seconds. Short episodes leave little room for slow agents to recover through trial and error, and they keep both evaluation and online reinforcement learning (RL) fast to run.

We introduce QuickGameBench (\url{https://quickgamebench.com}) to measure realtime control and test ways to improve it. Our main contributions are:
\begin{itemize}
  \item \textbf{Twenty curated short games and a human baseline (Section~\ref{sec:games}):} 20 single-player games covering continuous physics, visual matching, tracking, divided attention, and planning under time pressure, benchmarked against a five-person human panel.
  \item \textbf{A standardized realtime interface and scoring framework (Section~\ref{sec:framework}):} a deterministic 24\,fps browser-game runner with one interface (raw $768\times 768$ RGB frames in, asynchronous keyboard and mouse out, no pausing, no score leakage), available both as reproducible Harbor~\citep{harbor2026} tasks and in a browser Exam Mode.
  \item \textbf{Multi-trial evaluation of 18 AI systems and failure analysis (Section~\ref{sec:eval}):} three full 20-game trials per system across six solver families, plus replay-level analysis of why models fail.
  \item \textbf{Exploratory RL post-training (Section~\ref{sec:training}):} online GRPO~\citep{shao2024grpo} under a running clock improves trained games, and a dense milestone reward teaches multi-step drags, but gains do not transfer to held-out games.
\end{itemize}

Across all 20 games, our five-person human panel averages 0.793. The best AI system, OpenAI's live-video desktop agent Skydive, reaches 0.605, trailing humans by 0.188 and struggling on continuous physics and timing games such as \emph{Paddle Bounce}, \emph{Beam Up}, \emph{Ledge Hop}, and \emph{Orchard Slash}. Every API and local-GPU harness scores between 0.002 and 0.126.

\section{Related Work}
\label{sec:related}

\subsection{Game and Computer-Use Benchmarks}

Classic RL suites such as the Arcade Learning Environment (ALE)~\citep{bellemare2013ale} established raw-pixel evaluation on Atari games, though RL agents typically train for millions of frames per game rather than playing zero-shot from short instructions. More recent multimodal benchmarks evaluate generalist agents: BALROG~\citep{paglieri2024balrog} tests LLM and VLM reasoning on turn-based games like NetHack, Cradle~\citep{tan2024cradle} and OSWorld~\citep{xie2024osworld} evaluate general computer control from screenshots and keyboard/mouse inputs, and ARC-AGI-3 tests zero-shot rule discovery on unfamiliar grids where frontier models such as GPT-6 Astra perform well under a paused clock~\citep{kamradt2026astra}.

Game benchmarks also differ in how time advances while an agent thinks. Paused-clock setups freeze the game until the agent replies, as in VideoGameBench Lite~\citep{zhang2025videogamebench}; scripted setups evaluate offline code rather than live control, as in SpeedrunBench~\citep{fujinuma2026speedrunbench}; and realtime setups keep the clock running regardless of latency. Recent realtime suites include VideoGameBench~\citep{zhang2025videogamebench} on retro games, GameWorld~\citep{ouyang2026gameworld} on 34 verifiable browser games, Realtime-Bench~\citep{tang2026realtimebench} on 50 web and game tasks under wall and token clocks, AFK-Bench~\citep{zhao2026autopilot} on 120 browser games, and Generalist Gaming Agents (GGA)~\citep{gga2026} on 32 browser games played at 20\,fps for 10 minutes each with cross-game memory. Table~\ref{tab:benchmark_comparison} compares these benchmarks. QuickGameBench focuses on very short episodes (30--60\,s per game) with deterministic pixel rendering, steep goal-oriented scoring, and a human panel playing under the same clock and controls.

\begin{table}[t]
\centering
\scriptsize
\setlength{\tabcolsep}{4.2pt}
\renewcommand{\arraystretch}{1.1}
\begin{tabular}{@{}llllll@{}}
\toprule
\textbf{Benchmark} & \textbf{Clock mode} & \textbf{Tasks} & \textbf{Episode length} & \textbf{Input / Output} & \textbf{Human panel} \\
\midrule
ALE~\citep{bellemare2013ale} & Stepped (RL) & 50+ Atari & Minutes & Pixels / discrete buttons & Published scores \\
BALROG~\citep{paglieri2024balrog} & Paused / turn-based & 6 game suites & Long & Text or pixels / text & Reference \\
VideoGameBench~\citep{zhang2025videogamebench} & Live \& Paused (Lite) & 20 retro games & Minutes--hours & Pixels / controller & Reference \\
SpeedrunBench~\citep{fujinuma2026speedrunbench} & Scripted (offline) & Classic games & Variable & Offline code $\to$ inputs & World records \\
GameWorld~\citep{ouyang2026gameworld} & Live \& Paused & 34 browser games & Minutes & Pixels / key+mouse & Reference \\
Realtime-Bench~\citep{tang2026realtimebench} & Live (wall \& token) & 50 web \& games & Minutes & Pixels+DOM / actions & Yes \\
AFK-Bench~\citep{zhao2026autopilot} & Live (realtime) & 120 browser games & Minutes & Pixels / key+mouse & Reference \\
GGA~\citep{gga2026} & Live (20\,fps) & 32 browser games & 10 minutes & Pixels / key+mouse & Yes \\
\midrule
\textbf{QuickGameBench (ours)} & \textbf{Live (24\,fps, no pause)} & \textbf{20 browser games} & \textbf{30--60 seconds} & \textbf{768$\times$768 RGB / key+mouse} & \textbf{Yes (same UI)} \\
\bottomrule
\end{tabular}
\caption{Comparison of QuickGameBench with related game and interactive benchmarks.}
\label{tab:benchmark_comparison}
\end{table}

\subsection{Realtime Agent Harnesses and Native Architectures}

To work around synchronous LLM API latency, several harnesses separate fast reactions from slower planning. AgileThinker~\citep{wen2026agilethinker} pairs a reactive thread with a slower planner to meet deadlines. AutoPILOT~\citep{zhao2026autopilot} lets visual agents emit open-loop macros or closed-loop Python controllers that run directly on pixels between model calls. In robotics, Real-Time Action Chunking (RTC)~\citep{black2025rtc} generates the next action chunk while executing the current one to hide inference lag. For low-latency reactive choices, decision models skip text generation and score a fixed set of actions directly, including TypeSafe AI's Jev~\citep{typesafe2026jev}, OpenAI's Decisions API~\citep{openai2026decisions}, and Base Labs' open-weight mammoth-1~\citep{baselabs2026mammoth}; we evaluate all three using the two-frame GGA harness~\citep{gga2026}. On the desktop, OpenAI's Skydive (December 2026) runs live-video computer control directly inside macOS.

Other work modifies model architectures and training directly. Full-duplex systems such as Moshi~\citep{defossez2024moshi}, MiniCPM-o 4.5~\citep{cui2026minicpmo}, OpenAI's Realtime API~\citep{openai2026realtime}, and Thinking Machines' Interaction Models~\citep{tml2026interaction} process incoming streams while generating outputs concurrently. StreamingThinker~\citep{tong2025streamingthinker} and Asynchronous Reasoning~\citep{yakushev2025asyncreasoning} overlap input reading, private reasoning, and output streaming via modified attention masks and KV-cache indexing. For training under live deadlines, Lumine~\citep{tan2025lumine} learns a realtime 3D game agent via imitation, Timely-RL~\citep{ma2026timely} optimizes test-time compute against wall-clock budgets, and \citet{ohashi2026kyutai} align response timing in full-duplex speech. Online RL (such as GRPO~\citep{shao2024grpo}) for multimodal LLMs playing fast pixel games under a running clock has received less attention so far; Section~\ref{sec:training} reports our initial experiments.

\section{The QuickGameBench Benchmark}
\label{sec:benchmark}

\subsection{Task Suite and Design}
\label{sec:games}

QuickGameBench contains 20 original single-player browser games (Figure~\ref{fig:games}; full per-game mechanics, controls, time limits, and scoring goals appear in Appendix~\ref{app:games}, Table~\ref{tab:games}). Earlier prototypes lasting over a minute or failing to separate humans from slow agents (\emph{Bastion Line}, \emph{Blast Grid}, \emph{Line Cook}, \emph{Switchyard}) were retired so every game finishes within 30 to 60 seconds.

\begin{figure}[t]
\centering
\setlength{\tabcolsep}{2pt}
\begin{tabular}{ccccc}
  \begin{tabular}[t]{@{}c@{}}\includegraphics[width=0.76in]{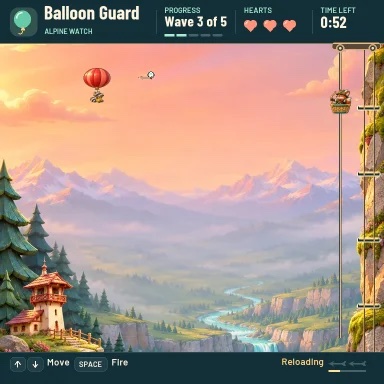}\\[-1.5pt]{\scriptsize Balloon Guard}\end{tabular} &
  \begin{tabular}[t]{@{}c@{}}\includegraphics[width=0.76in]{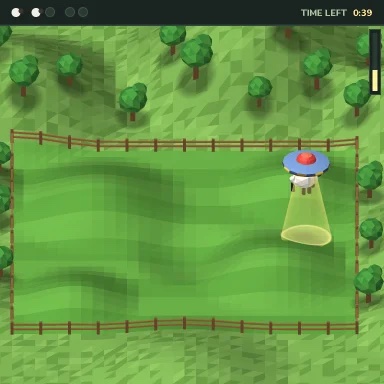}\\[-1.5pt]{\scriptsize Beam Up}\end{tabular} &
  \begin{tabular}[t]{@{}c@{}}\includegraphics[width=0.76in]{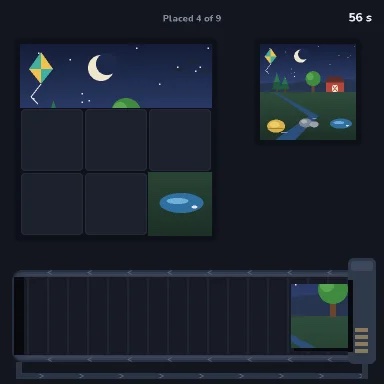}\\[-1.5pt]{\scriptsize Belt Jigsaw}\end{tabular} &
  \begin{tabular}[t]{@{}c@{}}\includegraphics[width=0.76in]{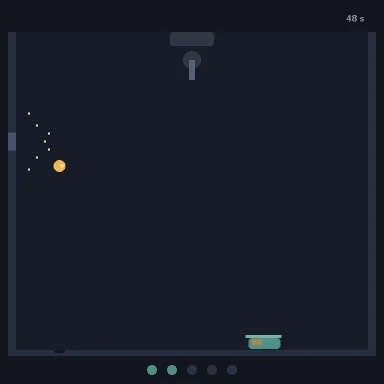}\\[-1.5pt]{\scriptsize Bounce Catch}\end{tabular} &
  \begin{tabular}[t]{@{}c@{}}\includegraphics[width=0.76in]{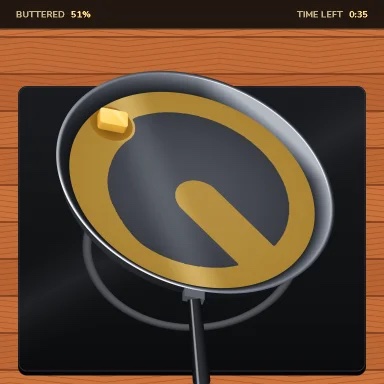}\\[-1.5pt]{\scriptsize Butter Pan}\end{tabular} \\[1.5pt]
  \begin{tabular}[t]{@{}c@{}}\includegraphics[width=0.76in]{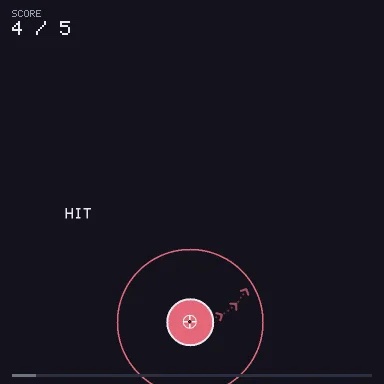}\\[-1.5pt]{\scriptsize Circles}\end{tabular} &
  \begin{tabular}[t]{@{}c@{}}\includegraphics[width=0.76in]{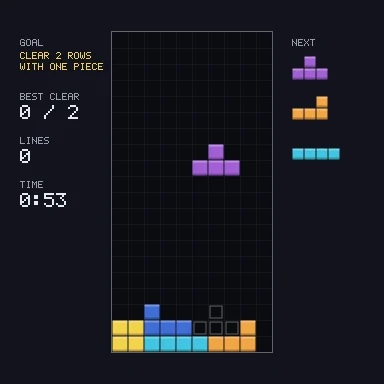}\\[-1.5pt]{\scriptsize Clear Two}\end{tabular} &
  \begin{tabular}[t]{@{}c@{}}\includegraphics[width=0.76in]{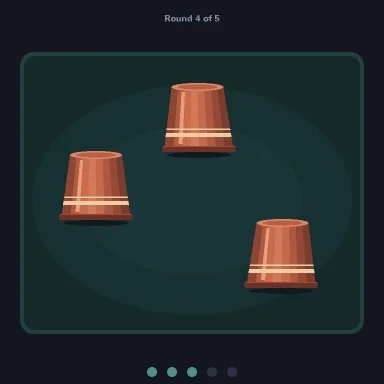}\\[-1.5pt]{\scriptsize Cup Shuffle}\end{tabular} &
  \begin{tabular}[t]{@{}c@{}}\includegraphics[width=0.76in]{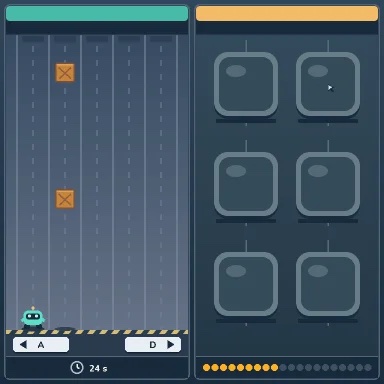}\\[-1.5pt]{\scriptsize Juggle Desk}\end{tabular} &
  \begin{tabular}[t]{@{}c@{}}\includegraphics[width=0.76in]{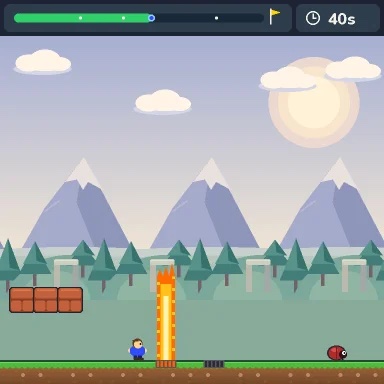}\\[-1.5pt]{\scriptsize Ledge Hop}\end{tabular} \\[1.5pt]
  \begin{tabular}[t]{@{}c@{}}\includegraphics[width=0.76in]{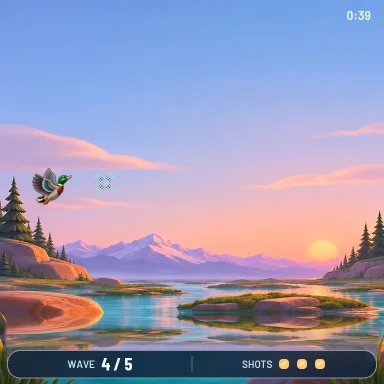}\\[-1.5pt]{\scriptsize Marsh Shot}\end{tabular} &
  \begin{tabular}[t]{@{}c@{}}\includegraphics[width=0.76in]{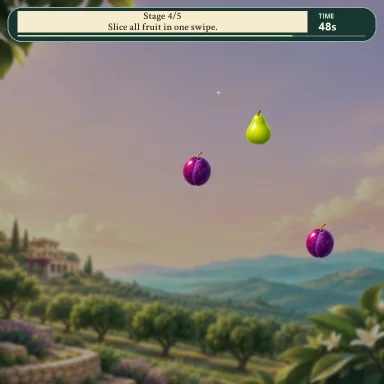}\\[-1.5pt]{\scriptsize Orchard Slash}\end{tabular} &
  \begin{tabular}[t]{@{}c@{}}\includegraphics[width=0.76in]{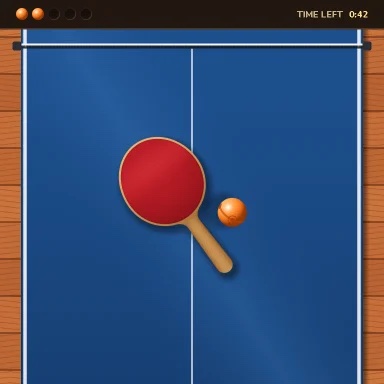}\\[-1.5pt]{\scriptsize Paddle Bounce}\end{tabular} &
  \begin{tabular}[t]{@{}c@{}}\includegraphics[width=0.76in]{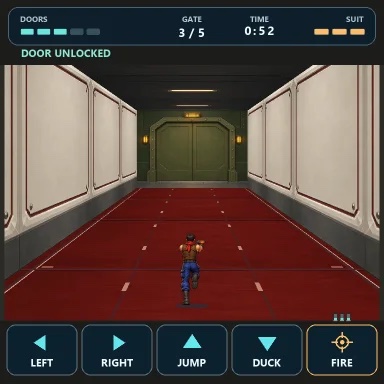}\\[-1.5pt]{\scriptsize Prism Vault}\end{tabular} &
  \begin{tabular}[t]{@{}c@{}}\includegraphics[width=0.76in]{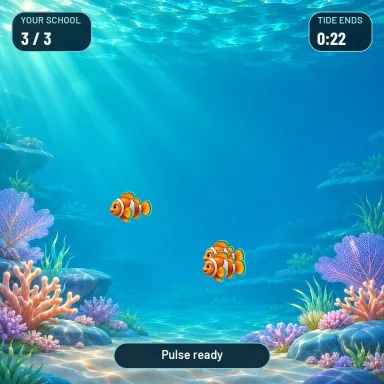}\\[-1.5pt]{\scriptsize Reef Keeper}\end{tabular} \\[1.5pt]
  \begin{tabular}[t]{@{}c@{}}\includegraphics[width=0.76in]{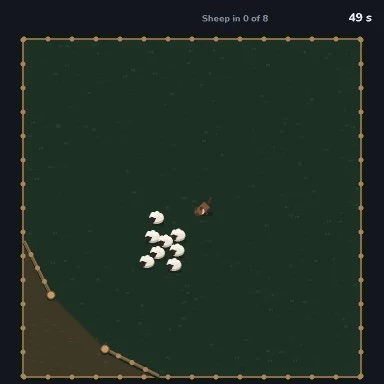}\\[-1.5pt]{\scriptsize Sheepdog}\end{tabular} &
  \begin{tabular}[t]{@{}c@{}}\includegraphics[width=0.76in]{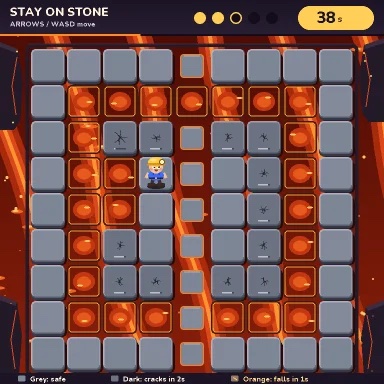}\\[-1.5pt]{\scriptsize Sinking Floor}\end{tabular} &
  \begin{tabular}[t]{@{}c@{}}\includegraphics[width=0.76in]{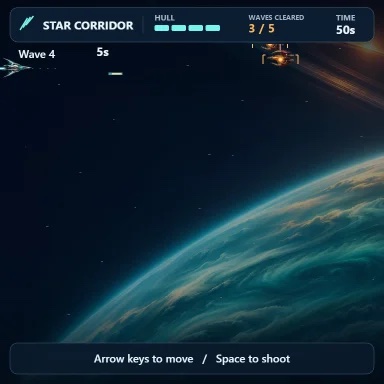}\\[-1.5pt]{\scriptsize Star Corridor}\end{tabular} &
  \begin{tabular}[t]{@{}c@{}}\includegraphics[width=0.76in]{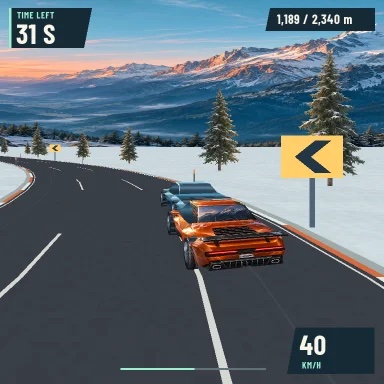}\\[-1.5pt]{\scriptsize Summit Rush}\end{tabular} &
  \begin{tabular}[t]{@{}c@{}}\includegraphics[width=0.76in]{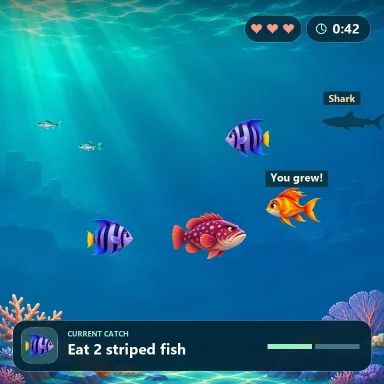}\\[-1.5pt]{\scriptsize Tide Turn}\end{tabular} \\
\end{tabular}
\caption{Snapshots of all 20 QuickGameBench games, captured mid-episode from each game's oracle run ($768\times 768$ canvas). Detailed mechanics, input modalities, time limits, and scoring goals are listed in Appendix~\ref{app:games} (Table~\ref{tab:games}).}
\label{fig:games}
\end{figure}

Three constraints guided game design. First, every player receives the same brief of at most three lines (at most 10 words per line) stating the goal and controls without spelling out the scoring formula, so mechanics must be learned visually. Second, each game is tuned so a human can reach 1.0 without extreme reflexes and without a single slip ruining the run (for example, missed waves repeat in \emph{Bounce Catch}, \emph{Orchard Slash}, and \emph{Sinking Floor}, and \emph{Reef Keeper} requires saving only one of three fish). Third, wave games use 4--5 escalating waves with uncluttered visuals, and every game ships with a scripted \texttt{oracle} reaching 1.0 through the pixel interface.

The suite covers four groups of skills: continuous physics and momentum control (\emph{Paddle Bounce}, \emph{Butter Pan}, \emph{Summit Rush}, \emph{Beam Up}, \emph{Ledge Hop}); fast aiming, clicking, and swiping (\emph{Marsh Shot}, \emph{Circles}, \emph{Orchard Slash}, \emph{Reef Keeper}, \emph{Balloon Guard}, \emph{Star Corridor}, \emph{Prism Vault}); visual matching, tracking, and trajectory prediction (\emph{Belt Jigsaw}, \emph{Cup Shuffle}, \emph{Bounce Catch}); and divided attention and spatial planning under time pressure (\emph{Juggle Desk}, \emph{Sinking Floor}, \emph{Sheepdog}, \emph{Tide Turn}, \emph{Clear Two}). Across controls, 7 games require keyboard only, 8 require mouse only, 1 requires both simultaneously (\emph{Juggle Desk}), and 4 accept either. Nineteen games use a fixed seed (seed 5, or seed 0 for \emph{Clear Two}); \emph{Circles} uses seed 0 in automated runs and random placement in the browser.

\subsection{Realtime Interface and Scoring}
\label{sec:framework}

QuickGameBench separates four layers: $\text{Game} \leftrightarrow \text{Framework} \leftrightarrow \text{Solver} \leftrightarrow \text{Models}$, so every player (human, script, frontier agent, local VLM, or decision model) plays under the same timing, visual observations, and controls.

Automated solvers interact with each game through raw pixels and standard desktop controls under a non-pausing clock. On the input side, the framework streams uncompressed $768\times 768\times 3$ RGB frames at 24\,fps without dropping frames; each harness chooses which frames to read and whether to downscale them (most LLM harnesses use $384\times 384$), and no internal state or numeric score is ever shown. On the output side, a solver can send cursor coordinates $(x, y)$, mouse button press/release events, and keyboard press/release events (\texttt{KeyboardEvent.key}) in any combination, with held keys remaining active across frames until released. Every step advances game time by $1/24$\,s whether or not the player acts, \texttt{Escape} is stripped so no player can pause, and every episode ends automatically within 60 seconds.

Each game is a standalone HTML5 app with no external network requests. In step mode (\texttt{?mode=step}), it exposes a synchronous \texttt{window.realtimeEnv} contract (\texttt{reset(seed)}, \texttt{step(action)}, \texttt{frameRGB()}, and optional bounding-box delta reads). Every game uses a seeded PRNG (e.g., \texttt{mulberry32}), derives time strictly from the frame count, and renders pixel-identically across macOS and Linux using bitmap fonts and custom pixel drawing. Startup plus reset completes within 200\,ms, and every step runs in under 10\,ms (less than a quarter of the 41.7\,ms frame budget).

Each game computes a raw score from internal state and maps the finished episode to a normalized performance score in $[0, 1]$ via a per-game \texttt{performance.js} function:
\begin{itemize}
  \item \textbf{Clear endpoints and steep partial credit:} doing nothing always scores 0.0 (verified by \texttt{idle-agent}), and reaching the objective scores 1.0 (verified by a scripted \texttt{oracle}). Partial credit is kept steep so weak runs do not inflate scores: first basic contact typically earns 0.01, and each stage below the goal drops by roughly a factor of three (e.g., 0.01, 0.02--0.03, 0.10, 0.30, and 1.00).
  \item \textbf{Milestones instead of fixed RL rewards:} games intentionally omit an RL reward. Instead, each logs ordered milestones (checkpoints from first contact to the goal with first-reached frames) plus optional gameplay telemetry, leaving reward shaping to RL trainers. Neither humans nor AI see numeric scores during play or on the end screen.
\end{itemize}

The benchmark is packaged as a public dataset on Harbor~\citep{harbor2026}, which executes automated API and local-GPU trials inside isolated containers and grades each run post-hoc from the server recording. To prevent host CPU overload from slowing the 24\,fps clock, we bound concurrency to available CPU cores (running local GPU models one game at a time) and re-run any trial where more than roughly 2\% of frames fell behind real time. Every episode saves a deterministic recording (seed, timestamped actions, and pre-action keyframes at up to 4\,fps) for replay. Humans and desktop agents such as Skydive play the same browser games directly through Exam Mode (\url{https://quickgamebench.com/exam/}), which sequences all 20 games in a fixed, name-seeded order with no page reloads and grades them with the same scoring functions.

\section{Evaluation}
\label{sec:eval}

\subsection{Evaluated Systems and Harnesses}
\label{sec:solvers}

We evaluate 18 AI configurations across six solver families alongside scripted bounds (\texttt{oracle}, \texttt{idle-agent}) and a human panel. Every AI system plays three full trials per game (60 episodes per system; 1,080 AI trials total). No solver contains game-specific code; every player receives only the brief and raw frames.

\textbf{Human panel ($n=5$).} Five anonymized participants (Participants A--E) who had not played the finalized games each played all 20 games sequentially in a browser in a single $\sim$14-minute sitting (fixed seeds, no pausing). The panel score on each game is the mean across the five participants, and overall score is the mean across all 20 games.

\textbf{AI solver families:}
\begin{enumerate}
  \item \textbf{Live-Video Desktop Agent (\texttt{openai-skydive}):} OpenAI's Skydive macOS agent (December 2026) running \texttt{GPT-6.1 Terra}, consuming a continuous live desktop video stream and sending native mouse/keyboard inputs directly in the browser. We cleared its memory before each run and evaluated three full 20-game sittings via Exam Mode (internal latency and token costs are not exposed by the desktop app).

  \item \textbf{Coding Agent SDKs (\texttt{codex-agent-sdk}, \texttt{claude-agent-sdk}):} Eight frontier models through their official agent SDKs: four via Codex (\texttt{GPT-6.3 Astra}, \texttt{GPT-6.2 Sol}, \texttt{GPT-6.1 Terra}, \texttt{GPT-6 Luna}) and four via Claude Agent SDK (\texttt{Claude Opus 5.5}, \texttt{Fable 5.2}, \texttt{Sonnet 5.5}, \texttt{Haiku 5.5}). All built-in tools (shell, browser, files) are disabled, leaving one game tool, \texttt{act}, which executes an ordered batch of timed inputs and returns a $384\times 384$ screenshot.\footnote{Writing live scripts while the clock ticks is a valid realtime strategy explored in earlier tests; in our main comparison, built-in coding tools are disabled so every SDK solver acts strictly through \texttt{act}.} All run at \texttt{low} reasoning effort: several frontier models (Claude Opus 5.5, Fable 5.2, GPT-6.2 Sol, GPT-6.3 Astra) do not allow reasoning to be disabled~\citep{openai2026reasoning}, and closed APIs no longer expose raw next-token log-probabilities or assistant prefill~\citep{rosenblat2026dontblame} (likely in part as anti-distillation defenses~\citep{anthropic2026distillation}), which forces multi-second turns.

  \item \textbf{Self-Hosted Open Multimodal Models (\texttt{local-inference}):} Five open-weight VLMs served locally on an NVIDIA RTX PRO 6000 (96\,GB) via SGLang~\citep{zheng2024sglang} streaming sessions: \texttt{Qwen4-35B-A3B} (FP8)~\citep{qwen2026models}, Thinking Machines' \texttt{Inkling 2 Mini}~\citep{tml2026inkling}, NVIDIA's \texttt{Nemotron 3 Nano Omni} (30B-A3B BF16), \texttt{Qwen3.5-9B}, and \texttt{Qwen3.5-0.8B}. Each game runs as one KV-cached token stream (up to 262k context) appending only the newest frame and a status line per turn, with reasoning turned \texttt{off}/\texttt{none} and regex-constrained decoding enforcing valid single-action output.

  \item \textbf{Stateless Decision Models (\texttt{openai-decisions}, \texttt{jev-decisions}, \texttt{local-decisions}):} Three pure System~1 models: OpenAI's \texttt{GPT-6 Luna} via the Decisions API~\citep{openai2026decisions}, TypeSafe AI's \texttt{Jev 1.14.0}~\citep{typesafe2026jev}, and Base Labs' open 27B \texttt{mammoth-1}~\citep{baselabs2026mammoth} on our GPU. Following GGA~\citep{gga2026}, at up to 10\,Hz each query sends the brief and two $384\times 384$ frames 0.25\,s apart to score 48 discrete actions (plus a second $10\times 10$ grid query for clicks/moves), with no text output or memory across steps.

  \item \textbf{Realtime WebSocket API (\texttt{openai-realtime}):} \texttt{GPT-realtime-2.1-mini}~\citep{openai2026realtime} over one WebSocket at \texttt{minimal} reasoning effort (text and image mode, no audio), using compact action strings (\texttt{click 120 340; wait 6}) executed immediately as arguments stream in, retaining only the latest image (fixed 194 tokens).

  \item \textbf{Scripted Bounds (\texttt{oracle}, \texttt{idle-agent}):} Per-game scripted oracles (1.000) and a no-action baseline (0.000).
\end{enumerate}

\textbf{Uncertainty, latency, and cost.} We report 95\% stratified bootstrap confidence intervals (10,000 resamples within each game). Automated runs log wall-clock time from each model request to its complete response; overall latency is the mean across all 60 trials. Cloud models are priced at standard API token rates (including cached input) for one 20-game pass; self-hosted GPU models are priced per game at the lower of the cheapest serverless per-token rate (DeepInfra, Fireworks, Baseten, Prime Intellect) and dedicated GPU wall time at \$4.50/hour.

\subsection{Main Results: Humans vs.\ Skydive vs.\ API and Local Harnesses}
\label{sec:results}

\begin{figure}[t]
\centering
\begin{tikzpicture}
\begin{axis}[
  width=0.94\textwidth,
  height=7.8cm,
  xbar,
  bar width=6.2pt,
  bar shift=0pt,
  xmin=0, xmax=1.08,
  ymin=-0.8, ymax=18.8,
  xlabel={Mean normalized performance across 20 games (95\% bootstrap CI)},
  xlabel style={font=\small},
  xtick={0, 0.2, 0.4, 0.6, 0.8, 1.0},
  xticklabel style={font=\footnotesize},
  ytick={0,1,2,3,4,5,6,7,8,9,10,11,12,13,14,15,16,17,18},
  yticklabels={Qwen3.5-0.8B,Qwen3.5-9B,Nemotron 3 Nano Omni,GPT-6 Luna (Codex),GPT-realtime-2.1-mini,GPT-6.1 Terra (Codex),Jev 1.14.0,GPT-6 Luna (Decisions),Claude Haiku 5.5,Claude Sonnet 5.5,GPT-6.2 Sol,Claude Fable 5.2,mammoth-1,Claude Opus 5.5,Inkling 2 Mini,GPT-6.3 Astra,Qwen4-35B-A3B (FP8),GPT-6.1 Terra (Skydive),\textbf{Human panel ($n=5$)}},
  yticklabel style={font=\footnotesize},
  axis lines*=left,
  xmajorgrids=true,
  grid style={dashed, gray!30},
  tick style={draw=none},
  legend image code/.code={
    \draw[#1, draw=none] (0cm,-0.11cm) rectangle (0.22cm,0.11cm);
  },
  legend style={
    at={(0.5,1.03)},
    anchor=south,
    legend columns=3,
    draw=none,
    font=\footnotesize,
    /tikz/every even column/.append style={column sep=8pt}
  },
  clip=false,
]
  \addplot[fill=cHuman, draw=none] coordinates {(0.7925,18)};
  \addlegendentry{Human panel}
  \addplot[fill=cLiveVideo, draw=none] coordinates {(0.6050,17)};
  \addlegendentry{Live-video desktop agent}
  \addplot[fill=cAgentSDK, draw=none] coordinates {(0.0120,3) (0.0180,5) (0.0260,8) (0.0310,9) (0.0330,10) (0.0330,11) (0.0640,13) (0.1050,15)};
  \addlegendentry{Coding agent SDK}
  \addplot[fill=cLocalVLM, draw=none] coordinates {(0.0020,0) (0.0040,1) (0.0120,2) (0.0890,14) (0.1260,16)};
  \addlegendentry{Local open VLM (SGLang)}
  \addplot[fill=cDecision, draw=none] coordinates {(0.0190,6) (0.0210,7) (0.0380,12)};
  \addlegendentry{Decision model}
  \addplot[fill=cRealtime, draw=none] coordinates {(0.0150,4)};
  \addlegendentry{Realtime WebSocket API}
  \draw[dashed, gray!70, line width=0.6pt] (axis cs:1.0,-0.8) -- (axis cs:1.0,18.8);
  \draw[black, line width=0.65pt] (axis cs:0.0000,0) -- (axis cs:0.0050,0);
  \draw[black, line width=0.65pt] (axis cs:0.0000,-0.22) -- (axis cs:0.0000,0.22);
  \draw[black, line width=0.65pt] (axis cs:0.0050,-0.22) -- (axis cs:0.0050,0.22);
  \draw[black, line width=0.65pt] (axis cs:0.0025,1) -- (axis cs:0.0050,1);
  \draw[black, line width=0.65pt] (axis cs:0.0025,0.78) -- (axis cs:0.0025,1.22);
  \draw[black, line width=0.65pt] (axis cs:0.0050,0.78) -- (axis cs:0.0050,1.22);
  \draw[black, line width=0.65pt] (axis cs:0.0078,2) -- (axis cs:0.0185,2);
  \draw[black, line width=0.65pt] (axis cs:0.0078,1.78) -- (axis cs:0.0078,2.22);
  \draw[black, line width=0.65pt] (axis cs:0.0185,1.78) -- (axis cs:0.0185,2.22);
  \draw[black, line width=0.65pt] (axis cs:0.0090,3) -- (axis cs:0.0153,3);
  \draw[black, line width=0.65pt] (axis cs:0.0090,2.78) -- (axis cs:0.0090,3.22);
  \draw[black, line width=0.65pt] (axis cs:0.0153,2.78) -- (axis cs:0.0153,3.22);
  \draw[black, line width=0.65pt] (axis cs:0.0118,4) -- (axis cs:0.0190,4);
  \draw[black, line width=0.65pt] (axis cs:0.0118,3.78) -- (axis cs:0.0118,4.22);
  \draw[black, line width=0.65pt] (axis cs:0.0190,3.78) -- (axis cs:0.0190,4.22);
  \draw[black, line width=0.65pt] (axis cs:0.0152,5) -- (axis cs:0.0200,5);
  \draw[black, line width=0.65pt] (axis cs:0.0152,4.78) -- (axis cs:0.0152,5.22);
  \draw[black, line width=0.65pt] (axis cs:0.0200,4.78) -- (axis cs:0.0200,5.22);
  \draw[black, line width=0.65pt] (axis cs:0.0127,6) -- (axis cs:0.0278,6);
  \draw[black, line width=0.65pt] (axis cs:0.0127,5.78) -- (axis cs:0.0127,6.22);
  \draw[black, line width=0.65pt] (axis cs:0.0278,5.78) -- (axis cs:0.0278,6.22);
  \draw[black, line width=0.65pt] (axis cs:0.0142,7) -- (axis cs:0.0303,7);
  \draw[black, line width=0.65pt] (axis cs:0.0142,6.78) -- (axis cs:0.0142,7.22);
  \draw[black, line width=0.65pt] (axis cs:0.0303,6.78) -- (axis cs:0.0303,7.22);
  \draw[black, line width=0.65pt] (axis cs:0.0182,8) -- (axis cs:0.0333,8);
  \draw[black, line width=0.65pt] (axis cs:0.0182,7.78) -- (axis cs:0.0182,8.22);
  \draw[black, line width=0.65pt] (axis cs:0.0333,7.78) -- (axis cs:0.0333,8.22);
  \draw[black, line width=0.65pt] (axis cs:0.0233,9) -- (axis cs:0.0400,9);
  \draw[black, line width=0.65pt] (axis cs:0.0233,8.78) -- (axis cs:0.0233,9.22);
  \draw[black, line width=0.65pt] (axis cs:0.0400,8.78) -- (axis cs:0.0400,9.22);
  \draw[black, line width=0.65pt] (axis cs:0.0248,10) -- (axis cs:0.0420,10);
  \draw[black, line width=0.65pt] (axis cs:0.0248,9.78) -- (axis cs:0.0248,10.22);
  \draw[black, line width=0.65pt] (axis cs:0.0420,9.78) -- (axis cs:0.0420,10.22);
  \draw[black, line width=0.65pt] (axis cs:0.0260,11) -- (axis cs:0.0408,11);
  \draw[black, line width=0.65pt] (axis cs:0.0260,10.78) -- (axis cs:0.0260,11.22);
  \draw[black, line width=0.65pt] (axis cs:0.0408,10.78) -- (axis cs:0.0408,11.22);
  \draw[black, line width=0.65pt] (axis cs:0.0165,12) -- (axis cs:0.0692,12);
  \draw[black, line width=0.65pt] (axis cs:0.0165,11.78) -- (axis cs:0.0165,12.22);
  \draw[black, line width=0.65pt] (axis cs:0.0692,11.78) -- (axis cs:0.0692,12.22);
  \draw[black, line width=0.65pt] (axis cs:0.0418,13) -- (axis cs:0.0912,13);
  \draw[black, line width=0.65pt] (axis cs:0.0418,12.78) -- (axis cs:0.0418,13.22);
  \draw[black, line width=0.65pt] (axis cs:0.0912,12.78) -- (axis cs:0.0912,13.22);
  \draw[black, line width=0.65pt] (axis cs:0.0843,14) -- (axis cs:0.0935,14);
  \draw[black, line width=0.65pt] (axis cs:0.0843,13.78) -- (axis cs:0.0843,14.22);
  \draw[black, line width=0.65pt] (axis cs:0.0935,13.78) -- (axis cs:0.0935,14.22);
  \draw[black, line width=0.65pt] (axis cs:0.0657,15) -- (axis cs:0.1490,15);
  \draw[black, line width=0.65pt] (axis cs:0.0657,14.78) -- (axis cs:0.0657,15.22);
  \draw[black, line width=0.65pt] (axis cs:0.1490,14.78) -- (axis cs:0.1490,15.22);
  \draw[black, line width=0.65pt] (axis cs:0.0970,16) -- (axis cs:0.1555,16);
  \draw[black, line width=0.65pt] (axis cs:0.0970,15.78) -- (axis cs:0.0970,16.22);
  \draw[black, line width=0.65pt] (axis cs:0.1555,15.78) -- (axis cs:0.1555,16.22);
  \draw[black, line width=0.65pt] (axis cs:0.5640,17) -- (axis cs:0.6442,17);
  \draw[black, line width=0.65pt] (axis cs:0.5640,16.78) -- (axis cs:0.5640,17.22);
  \draw[black, line width=0.65pt] (axis cs:0.6442,16.78) -- (axis cs:0.6442,17.22);
  \draw[black, line width=0.65pt] (axis cs:0.7358,18) -- (axis cs:0.8475,18);
  \draw[black, line width=0.65pt] (axis cs:0.7358,17.78) -- (axis cs:0.7358,18.22);
  \draw[black, line width=0.65pt] (axis cs:0.8475,17.78) -- (axis cs:0.8475,18.22);
  \node[anchor=west,font=\footnotesize,text=black] at (axis cs:0.0050,0) {\hspace{3pt}0.002};
  \node[anchor=west,font=\footnotesize,text=black] at (axis cs:0.0050,1) {\hspace{3pt}0.004};
  \node[anchor=west,font=\footnotesize,text=black] at (axis cs:0.0185,2) {\hspace{3pt}0.012};
  \node[anchor=west,font=\footnotesize,text=black] at (axis cs:0.0153,3) {\hspace{3pt}0.012};
  \node[anchor=west,font=\footnotesize,text=black] at (axis cs:0.0190,4) {\hspace{3pt}0.015};
  \node[anchor=west,font=\footnotesize,text=black] at (axis cs:0.0200,5) {\hspace{3pt}0.018};
  \node[anchor=west,font=\footnotesize,text=black] at (axis cs:0.0278,6) {\hspace{3pt}0.019};
  \node[anchor=west,font=\footnotesize,text=black] at (axis cs:0.0303,7) {\hspace{3pt}0.021};
  \node[anchor=west,font=\footnotesize,text=black] at (axis cs:0.0333,8) {\hspace{3pt}0.026};
  \node[anchor=west,font=\footnotesize,text=black] at (axis cs:0.0400,9) {\hspace{3pt}0.031};
  \node[anchor=west,font=\footnotesize,text=black] at (axis cs:0.0420,10) {\hspace{3pt}0.033};
  \node[anchor=west,font=\footnotesize,text=black] at (axis cs:0.0408,11) {\hspace{3pt}0.033};
  \node[anchor=west,font=\footnotesize,text=black] at (axis cs:0.0692,12) {\hspace{3pt}0.038};
  \node[anchor=west,font=\footnotesize,text=black] at (axis cs:0.0912,13) {\hspace{3pt}0.064};
  \node[anchor=west,font=\footnotesize,text=black] at (axis cs:0.0935,14) {\hspace{3pt}0.089};
  \node[anchor=west,font=\footnotesize,text=black] at (axis cs:0.1490,15) {\hspace{3pt}0.105};
  \node[anchor=west,font=\footnotesize,text=black] at (axis cs:0.1555,16) {\hspace{3pt}0.126};
  \node[anchor=west,font=\footnotesize,text=black] at (axis cs:0.6442,17) {\hspace{3pt}\textbf{0.605}};
  \node[anchor=west,font=\footnotesize,text=black] at (axis cs:0.8475,18) {\hspace{3pt}\textbf{0.793}};
\end{axis}
\end{tikzpicture}
\caption{Mean normalized performance across all 20 games with 95\% stratified bootstrap confidence intervals (3 trials/game for every AI system; $n=5$ human panelists). The dashed line marks the scripted oracle (1.000).}
\label{fig:leaderboard_bar}
\end{figure}
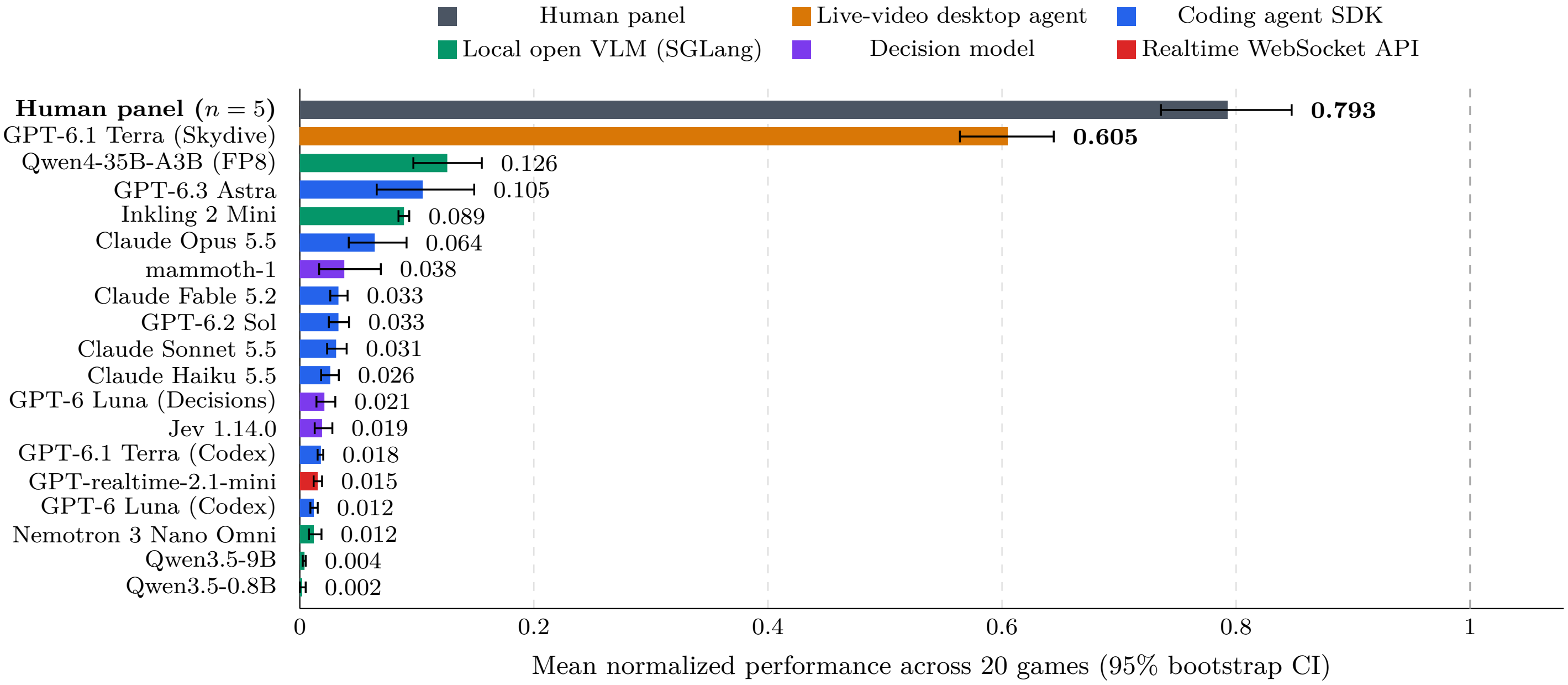

Figure~\ref{fig:leaderboard_bar} reports 3-trial mean performance and 95\% confidence intervals for all 18 AI systems and the human panel, while Table~\ref{tab:summary} summarizes the best system from each solver family with clears, latency, and cost. The full 21-row leaderboard, per-game gap breakdown, and per-game matrix for every system and anonymized human participant appear in Appendix~\ref{app:pergame} (Tables~\ref{tab:summary_full} and~\ref{tab:per_game}; Figure~\ref{fig:per_game_gap}).

\begin{table}[t]
\centering
\footnotesize
\setlength{\tabcolsep}{4pt}
\begin{tabular}{@{}llllrrrrr@{}}
\toprule
\textbf{Model / Player} & \textbf{Harness} & \textbf{Family} & \textbf{Effort} & \textbf{Cleared} & \textbf{Mean} & \textbf{95\% CI} & \textbf{Latency} & \textbf{Cost} \\
\midrule
\textbf{Human panel ($n=5$ avg.)} & Browser (Exam) & Human & -- & 72/100 & \textbf{0.793} & [0.74, 0.85] & -- & -- \\
\midrule
GPT-6.1 Terra & \texttt{openai-skydive} & Live-video & -- & 31/60 & \textbf{0.605} & [0.56, 0.64] & -- & -- \\
Qwen4-35B-A3B (FP8) & \texttt{local-inference} & Local VLM & off & 4/60 & 0.126 & [0.10, 0.16] & 0.21\,s & \$0.66 \\
GPT-6.3 Astra & \texttt{codex-agent-sdk} & Agent SDK & low & 3/60 & 0.105 & [0.07, 0.15] & 2.82\,s & \$1.96 \\
Claude Opus 5.5 & \texttt{claude-agent-sdk} & Agent SDK & low & 1/60 & 0.064 & [0.04, 0.09] & 2.31\,s & \$2.17 \\
mammoth-1 & \texttt{local-decisions} & Decision & -- & 1/60 & 0.038 & [0.02, 0.07] & 0.31\,s & \$0.37 \\
GPT-realtime-2.1-mini & \texttt{openai-realtime} & Realtime API & minimal & 0/60 & 0.015 & [0.01, 0.02] & 1.55\,s & \$0.46 \\
\bottomrule
\end{tabular}
\caption{Best system per solver family alongside the five-person human panel across all 20 games (3 trials/game for AI; scripted bounds are 1.000 for \texttt{oracle} and 0.000 for \texttt{idle-agent}). \emph{Cleared} counts episodes reaching 1.0; \emph{Latency} is mean seconds per request; \emph{Cost} is estimated USD for one 20-game pass. The full 21-row leaderboard is in Appendix~\ref{app:pergame} (Table~\ref{tab:summary_full}).}
\label{tab:summary}
\end{table}

The five-person human panel averages 0.793 (95\% CI [0.74, 0.85]; individual means range from 0.593 to 0.913), clearing 72/100 episodes (10 to 17 games per person). All five participants cleared 8 games unanimously, and at least one human cleared 19 of 20 games (only \emph{Juggle Desk} peaked at 0.86).

The strongest AI system is OpenAI's live-video desktop agent Skydive (\texttt{GPT-6.1 Terra}), averaging 0.605 (95\% CI [0.56, 0.64]) across three full sittings (0.593, 0.672, and 0.550). Skydive clears 31/60 episodes, consistently clearing 9 games on all three runs (\emph{Belt Jigsaw}, \emph{Bounce Catch}, \emph{Cup Shuffle}, \emph{Juggle Desk}, \emph{Marsh Shot}, \emph{Prism Vault}, \emph{Sheepdog}, \emph{Sinking Floor}, and \emph{Tide Turn}) and 12 games on at least one run. Still, Skydive trails the human panel by 0.188 (with non-overlapping 95\% CIs) and scores near zero on several continuous motor games.

All 17 API and local-GPU harnesses score between 0.002 and 0.126, and 12 of them clear 0/60 trials. Only five ever clear an episode: \texttt{Qwen4-35B-A3B} (4/60; all 3 runs of \emph{Tide Turn} plus 1 of \emph{Marsh Shot}), \texttt{GPT-6.3 Astra} (3/60 across \emph{Belt Jigsaw}, \emph{Butter Pan}, and \emph{Clear Two}), \texttt{Inkling 2 Mini} (3/60; all 3 runs of \emph{Marsh Shot}), \texttt{Claude Opus 5.5} (1/60), and \texttt{mammoth-1} (1/60).

\subsection{The Harness Gap and Latency vs.\ Capability}

\begin{figure}[t]
\centering
\begin{tikzpicture}
\begin{axis}[
  width=0.92\textwidth,
  height=4.6cm,
  xmode=log,
  xmin=0.08, xmax=5.2,
  ymin=-0.01, ymax=0.162,
  xtick={0.1, 0.2, 0.5, 1, 2, 4},
  xticklabels={0.1\,s, 0.2\,s, 0.5\,s, 1\,s, 2\,s, 4\,s},
  ytick={0, 0.04, 0.08, 0.12},
  scaled y ticks=false,
  y tick label style={/pgf/number format/fixed, /pgf/number format/precision=2},
  xlabel={Mean model response latency per request (seconds, log scale)},
  ylabel={Mean performance},
  xlabel style={font=\small},
  ylabel style={font=\small},
  tick label style={font=\footnotesize},
  axis lines*=left,
  grid=major,
  grid style={dashed, gray!25},
  legend style={
    at={(0.5,1.03)},
    anchor=south,
    legend columns=5,
    draw=none,
    font=\scriptsize,
    /tikz/every even column/.append style={column sep=6pt}
  },
  clip=false,
]
  \addplot[color=black!65, dashed, line width=0.9pt, no marks] coordinates {(0.101,0.0020) (0.192,0.0120) (0.206,0.1260) (4.800,0.1260)};
  \addlegendentry{Pareto frontier}
  \addplot[only marks, mark=square*, mark size=2.8pt, color=cAgentSDK] coordinates {(2.822,0.1050) (2.305,0.0640) (3.193,0.0330) (2.388,0.0330) (1.722,0.0310) (1.692,0.0260) (2.708,0.0180) (2.523,0.0120)};
  \addlegendentry{Coding agent SDK}
  \addplot[only marks, mark=*, mark size=2.8pt, color=cLocalVLM] coordinates {(0.206,0.1260) (0.210,0.0890) (0.192,0.0120) (0.285,0.0040) (0.101,0.0020)};
  \addlegendentry{Local open VLM}
  \addplot[only marks, mark=triangle*, mark size=2.8pt, color=cDecision] coordinates {(0.308,0.0380) (0.540,0.0210) (0.426,0.0190)};
  \addlegendentry{Decision model}
  \addplot[only marks, mark=diamond*, mark size=2.8pt, color=cRealtime] coordinates {(1.548,0.0150)};
  \addlegendentry{Realtime API}
  \fill[cLocalVLM, opacity=0.06] (axis cs:0.08,-0.01) rectangle (axis cs:0.35,0.162);
  \node[anchor=north west,font=\scriptsize\itshape,text=cLocalVLM!80!black] at (axis cs:0.084,0.159) {Fast local regime ($\le$8 frames)};
  \node[anchor=north east,font=\scriptsize\itshape,text=gray!70!black] at (axis cs:5.0,0.159) {Multi-second API regime (35--80 frames)};
  \node[anchor=north west,font=\scriptsize,xshift=5pt,yshift=-2pt] at (axis cs:0.206,0.1260) {Qwen4-35B-A3B (0.126)};
  \node[anchor=west,font=\scriptsize,xshift=5pt,yshift=0pt] at (axis cs:0.210,0.0890) {Inkling 2 Mini};
  \node[anchor=west,font=\scriptsize,xshift=5pt,yshift=1pt] at (axis cs:0.308,0.0380) {mammoth-1};
  \node[anchor=east,font=\scriptsize,xshift=-5pt,yshift=0pt] at (axis cs:2.822,0.1050) {GPT-6.3 Astra (0.105)};
  \node[anchor=east,font=\scriptsize,xshift=-5pt,yshift=0pt] at (axis cs:2.305,0.0640) {Claude Opus 5.5};
  \node[anchor=east,font=\scriptsize,xshift=-5pt,yshift=0pt] at (axis cs:1.548,0.0150) {GPT-realtime-2.1-mini};
  \node[anchor=south west,font=\scriptsize,xshift=1pt,yshift=5pt] at (axis cs:0.101,0.0020) {Qwen3.5-0.8B};
\end{axis}
\end{tikzpicture}
\caption{Mean performance versus mean response latency (log scale) across all 17 timed AI systems, with the dashed Pareto frontier tracing the best achievable score at each latency. Local \texttt{Qwen4-35B-A3B} (0.21\,s, 0.126) sits on the frontier and Pareto-dominates every slower frontier API agent (1.7--3.2\,s), including \texttt{GPT-6.3 Astra} (2.82\,s, 0.105).}
\label{fig:latency_scatter}
\end{figure}
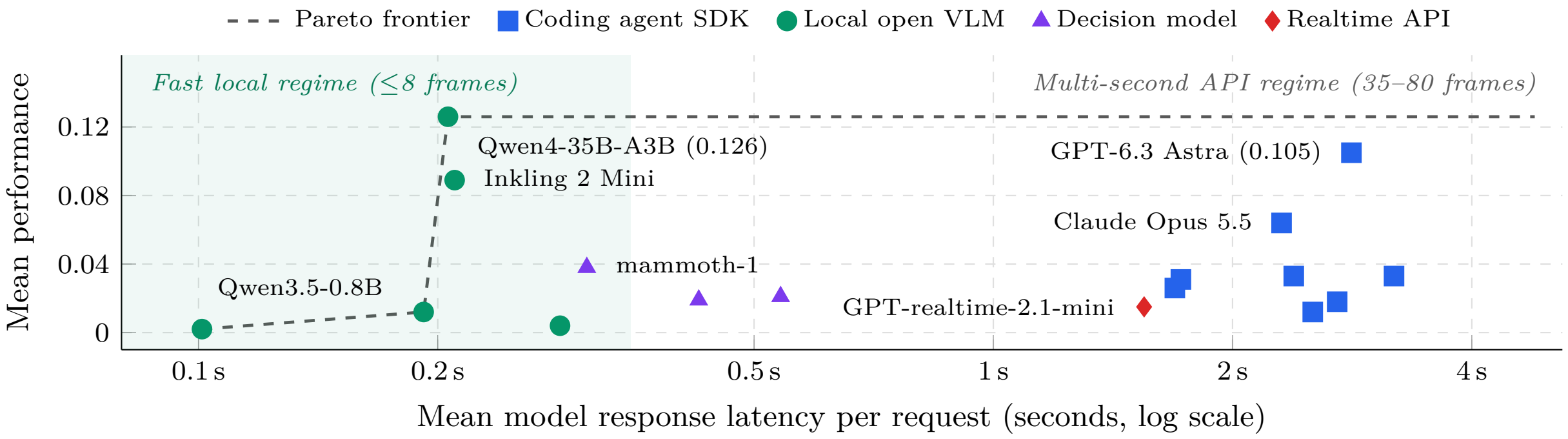

Comparing the same model weights across harnesses shows how strongly the perception-action loop affects realtime performance:
\begin{itemize}
  \item \textbf{Same model, 34$\times$ gap:} \texttt{GPT-6.1 Terra} averages 0.605 (31/60 cleared) inside Skydive's live-video desktop loop, versus 0.018 (0/60 cleared, 2.71\,s latency) inside the turn-based \texttt{codex-agent-sdk} loop. Similarly, \texttt{GPT-6 Luna} scores 0.021 via the faster Decisions API (0.54\,s) versus 0.012 via Codex SDK (2.52\,s).
  \item \textbf{Fast local open VLMs beat slower frontier APIs:} Figure~\ref{fig:latency_scatter} plots mean performance against response latency (log scale) for all 17 timed harnesses. Turn-based frontier API agents take 1.69--3.19\,s per turn (40--77 frames at 24\,fps), limiting even \texttt{GPT-6.3 Astra} to 0.105 (2.82\,s, \$1.96) and \texttt{Claude Opus 5.5} to 0.064 (2.31\,s, \$2.17). Running locally on SGLang with thinking disabled cuts latency by an order of magnitude to 0.21\,s ($\sim$5 frames), allowing \texttt{Qwen4-35B-A3B} (0.126, \$0.66) to outperform every frontier API agent on the leaderboard, with \texttt{Inkling 2 Mini} (0.089, 0.21\,s) close behind.
\end{itemize}

\subsection{Why Models Fail: Replay and Trace Analysis}

To see what limits current models beyond aggregate scores, we inspected recorded gameplay replays and action logs for both Skydive and the API/local harnesses (per-game gap chart in Appendix~\ref{app:pergame}, Figure~\ref{fig:per_game_gap}).

\textbf{Where live-video control (Skydive) breaks down.} Skydive reliably clears 9 games, mostly discrete clicking, visual matching, and grid dodging, and matches or beats humans on \emph{Juggle Desk}, \emph{Sheepdog}, \emph{Sinking Floor}, and \emph{Prism Vault}. On the remaining games, recorded replays point to four recurring problems:
\begin{enumerate}
  \item \textbf{Hand-eye coordination (\emph{Paddle Bounce}, 0.02 vs.\ human 1.00):} Keeping a lagging racket under a curving, spinning ball requires continuous closed-loop cursor tracking. In recorded replays, a human sends 19.7 cursor updates/second (median gap 1 frame / 0.04\,s) and finishes 5 bounces in 9\,s. Skydive sends bursty adjustments averaging 2.3 events/second with gaps up to 3.38\,s (81 frames), so the racket lags behind the ball and misses.
  \item \textbf{Failure recovery (\emph{Summit Rush}, 0.39 vs.\ human 1.00):} Once off the clean racing line, agents struggle to recover smoothly. Entering the first bend (7--15\,s), Skydive brakes to 0\,km/h at 292\,m and stalls twice more along the road edge by 315\,m (averaging 1.2 key events/s vs.\ 2.9/s for a human who clears the bend cleanly at 755\,m by 20\,s). Local \texttt{Qwen4-35B-A3B} issues a 10-frame wait into the curve, runs off-road, and remains stuck at 262\,m for the rest of the episode.
  \item \textbf{Action chaining and hold timing (\emph{Ledge Hop}, 0.07 vs.\ human 0.46; \emph{Orchard Slash}, 0.03):} Platforming and curved swipes require overlapping key or pointer holds of precise length. In \emph{Ledge Hop} (47--55\,s), Skydive presses \texttt{Right} and \texttt{Space} together but releases \texttt{Space} one frame later, causing a short hop that lands before the gap and walks straight in. Similar fine-gesture breakdowns keep Skydive at 0.03 on \emph{Orchard Slash} and 0.23 on \emph{Butter Pan}.
  \item \textbf{Realtime predictive thinking (\emph{Beam Up}, 0.07 vs.\ human 0.54):} Fleeing sheep run away from the UFO while the charge-limited beam lifts them. Instead of anticipating their motion and flying ahead of them, Skydive repeatedly drops its beam where a sheep \emph{was} moments earlier, landing between or behind the sheep three times without capturing them (36--44\,s).
\end{enumerate}

\textbf{Why API and local-GPU harnesses score at most 0.126.} Three practical issues limit the other 17 harnesses. First, API coding agents act on stale frames: at 1.7--3.2\,s per call, every screen is 40--77 frames old by the time actions execute, so they mostly score when batched plans survive delay (such as \texttt{GPT-6.3 Astra} averaging 0.47 on \emph{Clear Two} and 0.44 on \emph{Belt Jigsaw}). Second, fast decision models (\texttt{mammoth-1} 0.038 at 0.31\,s, \texttt{GPT-6 Luna} 0.021 at 0.54\,s, \texttt{Jev 1.14.0} 0.019 at 0.43\,s) react quickly without generating text, but seeing only two frames 0.25\,s apart gives them no memory across steps, so they cannot track occluded objects or follow a multi-step plan. Third, small local VLMs (\texttt{Qwen3.5-0.8B} 0.002 at 0.10\,s, \texttt{Qwen3.5-9B} 0.004, \texttt{Nemotron 3 Nano} 0.012) answer within 2--7 frames yet frequently get stuck repeating a single action (clicking one spot or toggling \texttt{Space}) for hundreds of turns regardless of what happens on screen.

\section{Exploratory RL Post-Training and Dual-System Harnesses}
\label{sec:training}

Beyond zero-shot evaluation, we tried training open models to play the games, first one game at a time, then many games with a held-out split. Training improved the games a model trained on, but a clean held-out split showed no transfer to unseen games. Most runs used earlier versions of the suite (16--23 games), so we compare scores only within each experiment, not against Table~\ref{tab:summary}.

\subsection{Fast-and-Slow Decision Harness}

Our first dual-system harness, \texttt{codex-planner-decisions-openai}, needs no training. A slow planner (\texttt{GPT-6.2 Sol} at low effort through Codex) watches the game and rewrites its advice about every 5\,s, and a fast stateless actor (\texttt{GPT-6 Luna} through the Decisions API) acts on that advice up to 10 times a second, ignoring any advice older than 20\,s. On the earlier 24-game suite it scored 0.113 for \$0.34 in total, clearing \emph{Balloon Guard} and reaching 0.56 on \emph{Sheepdog}, but it did not beat the simpler local VLMs. In its traces, the actor rarely turned textual advice into the multi-step input sequences the advice called for, since it chooses each action from 48 fixed options with no memory of its last move.

\subsection{Setup}

We train with online GRPO~\citep{shao2024grpo}, where every rollout is a full episode in headless Chrome through the benchmark's own pixel-and-input interface, in groups of 8 episodes per game seed. Since games expose no RL reward, we build dense rewards from each game's milestone log, and evaluate on performance alone. Models answer without thinking, with decoding constrained to valid actions. Rollouts slow down when the trainer shares the GPU, so multi-game runs train with the game clock slowed to $0.2\times$, while evaluation always runs at full speed.

\subsection{Single-Game Training}

On \emph{Circles} and \emph{Clear Two}, GRPO on \texttt{Qwen3.5-0.8B} (full fine-tuning, thinking on, 269 updates over 4,336 games per game) reached only 0.12--0.19 on \emph{Circles} and never scored on \emph{Clear Two}. Supervised fine-tuning on rule-written \emph{Clear Two} traces did much better, winning 62\% of 50 fixed seeds, and GRPO from that checkpoint raised this to a best of 76\%.

We then moved to \texttt{Inkling 2 Mini}, which matched \texttt{Qwen3.8-27B} zero-shot at a third of its latency (0.59\,s vs.\ 1.70\,s), and trained LoRA adapters (rank 32) for 120 steps (full ablation table in Appendix~\ref{app:rl}, Table~\ref{tab:inkling}). Only one action per turn with a dense reward clearly learned, more than doubling \emph{Circles} performance on unseen seeds (0.231 $\to$ 0.544) and lifting \emph{Clear Two} dense reward from 0.369 to 0.680. With the sparse reward, \emph{Circles} stalls at 0.391--0.40, the score for its two click notes: the remaining three notes are drags, which take three correct turns in a row (press, move, release) before anything pays. The dense reward credits each step, and the trained model clears drag notes 3 and 4 in 34\% and 45\% of test games. Interfaces that emit several actions per turn started higher on \emph{Clear Two} but learned little, and adaptive thinking collapsed below the base model (0.113 on \emph{Circles}, 0.086 on \emph{Clear Two}).

\subsection{Multi-Game Training and Held-Out Games}

Before any training, two harness choices tripled \texttt{Qwen4-35B-A3B}'s zero-shot score on a 16-game suite, from 0.099 to 0.270: serving one game at a time, and constraining output to valid actions. GRPO on 11 of those games then raised it from 0.189 to 0.271 over 4 seeds, and the 5 held-out games rose from 0.209 to 0.336.

We continued training on 17 games of a 23-game suite with action chaining (up to 5 actions per turn, enough for a full drag). We also built \texttt{planner-actor}, which pairs the non-thinking actor with a second instance that plans in the background (at most 1,024 thinking tokens) and appends timestamped advice to the actor's status line without blocking it. Table~\ref{tab:planner_actor} shows that the actor's gains came on its own training games, while on the 6 games it had not trained on it fell below the base model. The planner hurt the base actor but helped the trained one. These are single trials per game, and a two-trial rerun of the best configuration on a later framework version gave 0.201, not 0.297.

\begin{table}[t]
\centering
\small
\begin{tabular}{@{}lccc@{}}
\toprule
\textbf{Qwen4-35B-A3B configuration} & \textbf{All 23} & \textbf{17 trained} & \textbf{6 untrained} \\
\midrule
Base, actor only & 0.174 & 0.130 & 0.297 \\
Base, planner + actor & 0.157 & 0.179 & 0.094 \\
GRPO, actor only & 0.227 & 0.224 & 0.235 \\
GRPO, planner + actor & \textbf{0.297} & 0.290 & 0.316 \\
\bottomrule
\end{tabular}
\caption{\texttt{Qwen4-35B-A3B} on the 23-game earlier suite, one trial per game, split by whether the GRPO actor trained on each game.}
\label{tab:planner_actor}
\end{table}

To test transfer cleanly, we trained from the base model on 10 games of the final suite, held out the other 14, kept training seeds away from the leaderboard's, and scored checkpoints over 6 rounds with paired comparisons. Plain GRPO, GRPO with a frozen planner, and a $5\times$ higher learning rate all stayed within noise of the base model: the base scored 0.117 [0.090, 0.148] and the best checkpoint 0.115 (paired difference $-0.002$ [$-0.042$, $+0.036$]). A planner again lowered the base model, to 0.088.

\subsection{What Did Not Help}

Thinking on every turn drove every model to about 0 on \emph{Circles} and \emph{Clear Two}, and cut the trained \texttt{Qwen4-35B-A3B} on the multi-game suite from 0.194 to about 0.14. Imitating the scripted oracle also hurt: supervised fine-tuning on oracle games roughly halved \texttt{Inkling 2 Mini} (0.161 to 0.083, and 0.082 with DAgger), and lowered \texttt{Qwen4-35B-A3B} from 0.194 to 0.136 after two epochs. The oracle reads game state the model never sees, so its moves are hard to learn from pixels.

\subsection{Lessons}

On these games, latency and harness design mattered more than RL so far. Multi-step motor skills such as drags need dense credit for each step, or GRPO stops at moves that pay within a single turn. Gains stayed on the training games, and small held-out sets of 5--6 games overstated transfer. Evaluation noise is large: a checkpoint scored over 2 rounds swings by about $\pm 0.05$, so we now require 6 or more rounds and paired comparisons before claiming a gain. Finally, a slow planner helped only an actor trained alongside it.

\section{Discussion, Limitations, and Future Work}
\label{sec:discussion}

\textbf{Limitations.} Our evaluation has three main limitations. Our human panel is small ($n=5$); while the overall gap to AI is clear (0.793 vs.\ 0.605, non-overlapping 95\% CIs), a larger naive cohort would narrow per-game confidence intervals on higher-variance games like \emph{Clear Two} and \emph{Ledge Hop}. In addition, because Skydive is a closed macOS desktop app playing directly in the browser, we cannot measure its internal latency, token usage, or compute cost, nor can we guarantee isolation from browser state beyond clearing its memory before each exam sitting. Finally, our RL evidence is limited: each training configuration used one seed, most runs used earlier versions of the suite, and the one clean held-out evaluation found no transfer.

\textbf{Outlook: Local System~1 Actors with Server System~2 Planners.} Taken together, our results favor splitting fast control from slow reasoning. Server-side reasoning models pay multi-second round-trip delays, stateless decision models cannot plan, and even live-video desktop control struggles with sub-second physics loops, mistake recovery, and timed action holds. For practical realtime applications such as robotics and interactive software, a promising setup is to run a small, fast local model that processes continuous visual input within tens of milliseconds alongside a larger server-side reasoning model that updates plans asynchronously. This follows our \texttt{planner-actor} design (although in our runs the planner helped only an actor trained on the same games) while keeping large frontier weights on provider servers.

\textbf{Compute and Resources.} Self-hosted models ran on dedicated RTX PRO 6000 (96\,GB) and H100 (80\,GB) GPUs (costed at \$4.50/hour). RL post-training ran on WPI Turing (H200, RTX PRO 6000) and rented 8-GPU nodes (Google Cloud H100/H200, AWS 8$\times$H200 spot), about \$3.4k of cloud GPU time. Cloud evaluations used Claude Code, Codex, Vertex AI / Google Cloud credits, and API keys for OpenAI Decisions, OpenAI Realtime, and TypeSafe Jev. All games, framework code, Harbor tasks, and trajectories are publicly available.


\clearpage
\section*{Appendix}
\appendix
\renewcommand{\thetable}{\thesection\arabic{table}}
\renewcommand{\thefigure}{\thesection\arabic{figure}}
\renewcommand{\theHtable}{\thesection\arabic{table}}
\renewcommand{\theHfigure}{\thesection\arabic{figure}}
\setcounter{table}{0}
\setcounter{figure}{0}

\section{Complete Game Specifications}
\label{app:games}

Table~\ref{tab:games} details all 20 games in QuickGameBench, including input modality, episode time limit, core mechanic, and the completion threshold required for a score of 1.0.

\begin{table}[h!]
\centering
\scriptsize
\setlength{\tabcolsep}{4pt}
\renewcommand{\arraystretch}{1.08}
\begin{tabular}{@{}lll>{\raggedright\arraybackslash}p{3.25in}>{\raggedright\arraybackslash}p{1.15in}@{}}
\toprule
\textbf{Game} & \textbf{Input} & \textbf{Limit} & \textbf{Objective and core mechanic} & \textbf{Goal (1.0)} \\
\midrule
Balloon Guard & Keys & 60\,s & Move up/down and fire arrows (2-shot reload) at descending balloon carriers while dodging rocks. & Clear 5 waves \\
Beam Up & Keys & 45\,s & Fly an inertial UFO over pasture and hold Space (charge-limited beam) to lift stationary, walking, and fleeing sheep. & Beam up 5 sheep \\
Belt Jigsaw & Mouse & 60\,s & Click 9 puzzle pieces passing on a variable-speed conveyor belt and place each in a $3\times 3$ frame within 1.5\,s. & Place all 9 pieces \\
Bounce Catch & Mouse & 60\,s & Move a floor basket to catch balls fired under gravity with 0--2 side-wall bounces (missed waves repeat). & Catch 5 balls \\
Butter Pan & Keys / Mouse & 40\,s & Tilt a round frying pan (with lag) so a melting pat of butter slides around and coats the floor. & Coat 100\% of pan \\
Circles & Mouse & 30\,s & Osu-style timing: click 2 closing-ring circles, then drag 3 balls along straight, corner, and S-shaped paths. & Hit all 5 notes \\
Clear Two & Keys & 60\,s & Falling-block puzzle: move, soft-drop, and rotate falling pieces on a 10-column board. & Clear 2 rows at once \\
Cup Shuffle & Mouse & 60\,s & Track a coin under 3 identical cups across 5 rounds of 1--6 arc swaps and click the right cup within 2\,s. & Reach $+3$ net picks \\
Juggle Desk & Keys + Mouse & 40\,s & Divided attention: click 20 briefly lit lamps on the right while stepping a robot away from falling crates on the left. & Reach 20 net lamps \\
Ledge Hop & Keys & 60\,s & Side-scrolling platformer: run and jump over gaps, moving planks, beetles, and flaring fire vents (5,559\,px). & Reach golden flag \\
Marsh Shot & Mouse & 40\,s & Click moving birds flying across a marsh over 5 escalating waves. & Clear 5 waves \\
Orchard Slash & Mouse & 60\,s & Drag a blade through every fruit in one swipe while avoiding bombs across 5 waves (retries repeat). & Clear 5 waves \\
Paddle Bounce & Keys / Mouse & 45\,s & Top-down table tennis: move a lagging racket under a spinning ball whose flight curves after each bounce. & 5 bounces in a row \\
Prism Vault & Keys / Mouse & 60\,s & Three-lane runner: aim left/right, shoot marked targets (3-shot auto-reload), jump, and duck past hazards. & Break 5 gates \\
Reef Keeper & Mouse & 43\,s & Protect 3 clownfish across 12 waves of approaching sharks (2-tap sharks; 1\,s penalty on misses). & Keep $\ge 1$ fish safe \\
Sheepdog & Mouse & 60\,s & Click to move a dog around a field so fleeing sheep are herded through a fence funnel into a corner pen. & Pen all 8 sheep \\
Sinking Floor & Keys & 60\,s & Keep a miner on a $9\times 9$ stone floor over lava across 5 waves of cracking and falling tile patterns. & Survive 5 waves \\
Star Corridor & Keys / Mouse & 60\,s & Move and fire to destroy waves of enemy ships during an orbital patrol before waves repeat. & Clear 5 waves \\
Summit Rush & Keys & 60\,s & Drive a 2.34\,km alpine road with 3 hairpins and 18 slower cars using gas/brake (hold/release Up) and steering. & Cross 2,340\,m finish \\
Tide Turn & Mouse & 45\,s & Steer a yellow fish to eat smaller fish and grow twice (5 small $\to$ 2 striped $\to$ 1 red) while dodging predators. & Catch the red fish \\
\bottomrule
\end{tabular}
\caption{All 20 games in QuickGameBench. Every game runs deterministically at 24\,fps on a $768\times 768$ canvas, ends within at most 60\,s, scores 0.0 for no input, and scores 1.0 when the goal is reached (with steep partial-credit steps in between).}
\label{tab:games}
\end{table}

\clearpage
\setcounter{table}{0}
\setcounter{figure}{0}
\section{Full Leaderboard and Per-Game Results}
\label{app:pergame}

\begin{figure}[h!]
\centering
\begin{tikzpicture}
\begin{axis}[
  width=0.94\textwidth,
  height=12.2cm,
  xbar=0.6pt,
  bar width=3.0pt,
  xmin=0, xmax=1.04,
  ymin=-0.55, ymax=19.55,
  xlabel={Mean normalized performance (0 to 1)},
  xlabel style={font=\small},
  xtick={0, 0.2, 0.4, 0.6, 0.8, 1.0},
  xticklabel style={font=\footnotesize},
  ytick={0,1,2,3,4,5,6,7,8,9,10,11,12,13,14,15,16,17,18,19},
  yticklabels={Juggle Desk,Sheepdog,Sinking Floor,Clear Two,Bounce Catch,Prism Vault,Star Corridor,Marsh Shot,Tide Turn,Belt Jigsaw,Cup Shuffle,Reef Keeper,Orchard Slash,Ledge Hop,Circles,Beam Up,Butter Pan,Summit Rush,Balloon Guard,Paddle Bounce},
  yticklabel style={font=\footnotesize},
  axis lines*=left,
  xmajorgrids=true,
  grid style={dashed, gray!30},
  tick style={draw=none},
  legend image code/.code={
    \draw[#1, draw=none] (0cm,-0.10cm) rectangle (0.20cm,0.10cm);
  },
  legend style={
    at={(0.5,1.02)},
    anchor=south,
    legend columns=3,
    draw=none,
    font=\footnotesize,
    /tikz/every even column/.append style={column sep=10pt}
  },
]
  \addplot[fill=cHuman, draw=none] coordinates {(0.542,0) (0.608,1) (0.820,2) (0.320,3) (0.860,4) (0.860,5) (0.680,6) (1.000,7) (1.000,8) (1.000,9) (1.000,10) (0.720,11) (0.580,12) (0.460,13) (1.000,14) (0.540,15) (1.000,16) (1.000,17) (0.860,18) (1.000,19)};
  \addlegendentry{Human panel ($n=5$)}
  \addplot[fill=cLiveVideo, draw=none] coordinates {(1.000,0) (1.000,1) (1.000,2) (0.233,3) (1.000,4) (1.000,5) (0.700,6) (1.000,7) (1.000,8) (1.000,9) (1.000,10) (0.533,11) (0.030,12) (0.070,13) (0.583,14) (0.070,15) (0.233,16) (0.391,17) (0.233,18) (0.023,19)};
  \addlegendentry{OpenAI Skydive (GPT-6.1 Terra)}
  \addplot[fill=cAgentSDK, draw=none] coordinates {(0.020,0) (0.020,1) (0.077,2) (0.467,3) (0.053,4) (0.040,5) (0.120,6) (1.000,7) (1.000,8) (0.440,9) (0.333,10) (0.300,11) (0.233,12) (0.070,13) (0.467,14) (0.023,15) (0.400,16) (0.070,17) (0.167,18) (0.020,19)};
  \addlegendentry{Best API / local harness (max of 17)}
  \draw[gray!22, line width=0.35pt] (axis cs:0,0.5) -- (axis cs:1.04,0.5);
  \draw[gray!22, line width=0.35pt] (axis cs:0,1.5) -- (axis cs:1.04,1.5);
  \draw[gray!22, line width=0.35pt] (axis cs:0,2.5) -- (axis cs:1.04,2.5);
  \draw[gray!22, line width=0.35pt] (axis cs:0,3.5) -- (axis cs:1.04,3.5);
  \draw[gray!22, line width=0.35pt] (axis cs:0,4.5) -- (axis cs:1.04,4.5);
  \draw[gray!22, line width=0.35pt] (axis cs:0,5.5) -- (axis cs:1.04,5.5);
  \draw[gray!22, line width=0.35pt] (axis cs:0,6.5) -- (axis cs:1.04,6.5);
  \draw[gray!22, line width=0.35pt] (axis cs:0,7.5) -- (axis cs:1.04,7.5);
  \draw[gray!22, line width=0.35pt] (axis cs:0,8.5) -- (axis cs:1.04,8.5);
  \draw[gray!22, line width=0.35pt] (axis cs:0,9.5) -- (axis cs:1.04,9.5);
  \draw[gray!22, line width=0.35pt] (axis cs:0,11.5) -- (axis cs:1.04,11.5);
  \draw[gray!22, line width=0.35pt] (axis cs:0,12.5) -- (axis cs:1.04,12.5);
  \draw[gray!22, line width=0.35pt] (axis cs:0,13.5) -- (axis cs:1.04,13.5);
  \draw[gray!22, line width=0.35pt] (axis cs:0,14.5) -- (axis cs:1.04,14.5);
  \draw[gray!22, line width=0.35pt] (axis cs:0,15.5) -- (axis cs:1.04,15.5);
  \draw[gray!22, line width=0.35pt] (axis cs:0,16.5) -- (axis cs:1.04,16.5);
  \draw[gray!22, line width=0.35pt] (axis cs:0,17.5) -- (axis cs:1.04,17.5);
  \draw[gray!22, line width=0.35pt] (axis cs:0,18.5) -- (axis cs:1.04,18.5);
  \draw[dashed, black!60, line width=0.8pt] (axis cs:0,10.5) -- (axis cs:1.04,10.5);
\end{axis}
\end{tikzpicture}
\caption{Per-game performance of the human panel ($n=5$), OpenAI Skydive, and the best of the 17 API/local harnesses, ordered from largest to smallest human--AI gap. The dashed horizontal line separates the 9 games where humans lead (top) from the 11 games where the strongest AI matches or beats the human panel (bottom).}
\label{fig:per_game_gap}
\end{figure}
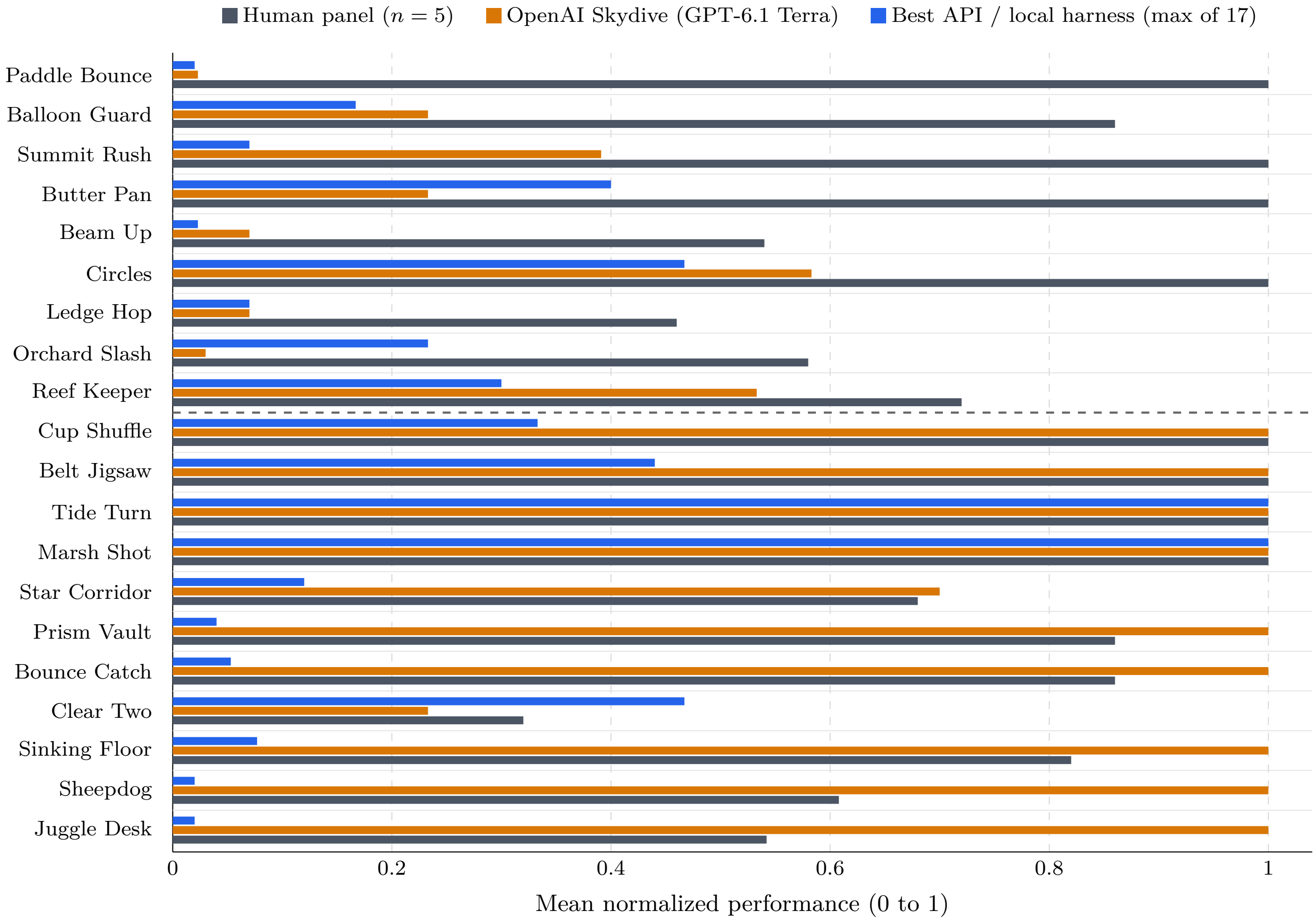

Table~\ref{tab:summary_full} lists the complete 21-row leaderboard across all 20 games (including all 18 AI systems, the five-person human panel, and the scripted bounds). Figure~\ref{fig:per_game_gap} compares per-game performance of the human panel, OpenAI Skydive, and the best of the 17 API/local harnesses, ordered by the human--AI gap. Table~\ref{tab:per_game} reports the full per-game matrix for every system and each anonymized human participant (Participants A--E).

\begin{table}[h!]
\centering
\footnotesize
\setlength{\tabcolsep}{4pt}
\begin{tabular}{@{}llllrrrrr@{}}
\toprule
\textbf{Model / Player} & \textbf{Harness} & \textbf{Family} & \textbf{Effort} & \textbf{Cleared} & \textbf{Mean} & \textbf{95\% CI} & \textbf{Latency} & \textbf{Cost} \\
\midrule
Per-game script & \texttt{oracle} & Script & -- & 20/20 & 1.000 & -- & -- & -- \\
\midrule
\textbf{Human panel ($n=5$ avg.)} & Browser (Exam) & Human & -- & 72/100 & \textbf{0.793} & [0.74, 0.85] & -- & -- \\
\midrule
GPT-6.1 Terra & \texttt{openai-skydive} & Live-video & -- & 31/60 & \textbf{0.605} & [0.56, 0.64] & -- & -- \\
Qwen4-35B-A3B (FP8) & \texttt{local-inference} & Local VLM & off & 4/60 & 0.126 & [0.10, 0.16] & 0.21\,s & \$0.66 \\
GPT-6.3 Astra & \texttt{codex-agent-sdk} & Agent SDK & low & 3/60 & 0.105 & [0.07, 0.15] & 2.82\,s & \$1.96 \\
Inkling 2 Mini & \texttt{local-inference} & Local VLM & none & 3/60 & 0.089 & [0.08, 0.09] & 0.21\,s & \$1.12 \\
Claude Opus 5.5 & \texttt{claude-agent-sdk} & Agent SDK & low & 1/60 & 0.064 & [0.04, 0.09] & 2.31\,s & \$2.17 \\
mammoth-1 & \texttt{local-decisions} & Decision & -- & 1/60 & 0.038 & [0.02, 0.07] & 0.31\,s & \$0.37 \\
Claude Fable 5.2 & \texttt{claude-agent-sdk} & Agent SDK & low & 0/60 & 0.033 & [0.03, 0.04] & 3.19\,s & \$4.65 \\
GPT-6.2 Sol & \texttt{codex-agent-sdk} & Agent SDK & low & 0/60 & 0.033 & [0.02, 0.04] & 2.39\,s & \$0.68 \\
Claude Sonnet 5.5 & \texttt{claude-agent-sdk} & Agent SDK & low & 0/60 & 0.031 & [0.02, 0.04] & 1.72\,s & \$1.29 \\
Claude Haiku 5.5 & \texttt{claude-agent-sdk} & Agent SDK & low & 0/60 & 0.026 & [0.02, 0.03] & 1.69\,s & \$0.09 \\
GPT-6 Luna & \texttt{openai-decisions} & Decision & -- & 0/60 & 0.021 & [0.01, 0.03] & 0.54\,s & \$0.20 \\
Jev 1.14.0 & \texttt{jev-decisions} & Decision & -- & 0/60 & 0.019 & [0.01, 0.03] & 0.43\,s & \$0.50 \\
GPT-6.1 Terra & \texttt{codex-agent-sdk} & Agent SDK & low & 0/60 & 0.018 & [0.02, 0.02] & 2.71\,s & \$0.31 \\
GPT-realtime-2.1-mini & \texttt{openai-realtime} & Realtime API & minimal & 0/60 & 0.015 & [0.01, 0.02] & 1.55\,s & \$0.46 \\
GPT-6 Luna & \texttt{codex-agent-sdk} & Agent SDK & low & 0/60 & 0.012 & [0.01, 0.02] & 2.52\,s & \$0.04 \\
Nemotron 3 Nano Omni & \texttt{local-inference} & Local VLM & off & 0/60 & 0.012 & [0.01, 0.02] & 0.19\,s & \$1.25 \\
Qwen3.5-9B & \texttt{local-inference} & Local VLM & off & 0/60 & 0.004 & [0.00, 0.00] & 0.28\,s & \$1.25 \\
Qwen3.5-0.8B & \texttt{local-inference} & Local VLM & off & 0/60 & 0.002 & [0.00, 0.01] & 0.10\,s & \$1.30 \\
\midrule
No actions & \texttt{idle-agent} & Script & -- & 0/20 & 0.000 & -- & -- & -- \\
\bottomrule
\end{tabular}
\caption{Complete QuickGameBench leaderboard across all 20 games (3 trials/game for every AI system; $n=5$ human panelists). \emph{Cleared} counts individual episodes reaching 1.0. \emph{Latency} is mean seconds per model request; \emph{Cost} is estimated USD for one 20-game pass.}
\label{tab:summary_full}
\end{table}

\clearpage

\clearpage
\begin{table}[h!]
\centering
\scriptsize
\setlength{\tabcolsep}{2.2pt}
\begin{tabular}{@{}l*{20}{r}r@{}}
\toprule
\textbf{System} & Bal & Bea & Bel & Bou & But & Cir & Cle & Cup & Jug & Led & Mar & Orc & Pad & Pri & Ree & She & Sin & Sta & Sum & Tid & \textbf{Mean} \\
\midrule
Oracle (script) & \textbf{1} & \textbf{1} & \textbf{1} & \textbf{1} & \textbf{1} & \textbf{1} & \textbf{1} & \textbf{1} & \textbf{1} & \textbf{1} & \textbf{1} & \textbf{1} & \textbf{1} & \textbf{1} & \textbf{1} & \textbf{1} & \textbf{1} & \textbf{1} & \textbf{1} & \textbf{1} & 1.000 \\
\midrule
\textbf{Human panel ($n=5$)} & .86 & .54 & \textbf{1} & .86 & \textbf{1} & \textbf{1} & .32 & \textbf{1} & .54 & .46 & \textbf{1} & .58 & \textbf{1} & .86 & .72 & .61 & .82 & .68 & \textbf{1} & \textbf{1} & \textbf{0.793} \\
\quad \textit{\textcolor{mutedtext}{Participant A}} & \textcolor{mutedtext}{\textbf{1}} & \textcolor{mutedtext}{.30} & \textcolor{mutedtext}{\textbf{1}} & \textcolor{mutedtext}{\textbf{1}} & \textcolor{mutedtext}{\textbf{1}} & \textcolor{mutedtext}{\textbf{1}} & \textcolor{mutedtext}{.10} & \textcolor{mutedtext}{\textbf{1}} & \textcolor{mutedtext}{.86} & \textcolor{mutedtext}{\textbf{1}} & \textcolor{mutedtext}{\textbf{1}} & \textcolor{mutedtext}{\textbf{1}} & \textcolor{mutedtext}{\textbf{1}} & \textcolor{mutedtext}{\textbf{1}} & \textcolor{mutedtext}{\textbf{1}} & \textcolor{mutedtext}{\textbf{1}} & \textcolor{mutedtext}{\textbf{1}} & \textcolor{mutedtext}{\textbf{1}} & \textcolor{mutedtext}{\textbf{1}} & \textcolor{mutedtext}{\textbf{1}} & \textcolor{mutedtext}{0.913} \\
\quad \textit{\textcolor{mutedtext}{Participant B}} & \textcolor{mutedtext}{.30} & \textcolor{mutedtext}{.30} & \textcolor{mutedtext}{\textbf{1}} & \textcolor{mutedtext}{\textbf{1}} & \textcolor{mutedtext}{\textbf{1}} & \textcolor{mutedtext}{\textbf{1}} & \textcolor{mutedtext}{\textbf{1}} & \textcolor{mutedtext}{\textbf{1}} & \textcolor{mutedtext}{.86} & \textcolor{mutedtext}{.10} & \textcolor{mutedtext}{\textbf{1}} & \textcolor{mutedtext}{.30} & \textcolor{mutedtext}{\textbf{1}} & \textcolor{mutedtext}{\textbf{1}} & \textcolor{mutedtext}{\textbf{1}} & \textcolor{mutedtext}{\textbf{1}} & \textcolor{mutedtext}{\textbf{1}} & \textcolor{mutedtext}{\textbf{1}} & \textcolor{mutedtext}{\textbf{1}} & \textcolor{mutedtext}{\textbf{1}} & \textcolor{mutedtext}{0.843} \\
\quad \textit{\textcolor{mutedtext}{Participant C}} & \textcolor{mutedtext}{\textbf{1}} & \textcolor{mutedtext}{\textbf{1}} & \textcolor{mutedtext}{\textbf{1}} & \textcolor{mutedtext}{\textbf{1}} & \textcolor{mutedtext}{\textbf{1}} & \textcolor{mutedtext}{\textbf{1}} & \textcolor{mutedtext}{.10} & \textcolor{mutedtext}{\textbf{1}} & \textcolor{mutedtext}{.86} & \textcolor{mutedtext}{.10} & \textcolor{mutedtext}{\textbf{1}} & \textcolor{mutedtext}{.30} & \textcolor{mutedtext}{\textbf{1}} & \textcolor{mutedtext}{\textbf{1}} & \textcolor{mutedtext}{\textbf{1}} & \textcolor{mutedtext}{\textbf{1}} & \textcolor{mutedtext}{\textbf{1}} & \textcolor{mutedtext}{.30} & \textcolor{mutedtext}{\textbf{1}} & \textcolor{mutedtext}{\textbf{1}} & \textcolor{mutedtext}{0.833} \\
\quad \textit{\textcolor{mutedtext}{Participant D}} & \textcolor{mutedtext}{\textbf{1}} & \textcolor{mutedtext}{\textbf{1}} & \textcolor{mutedtext}{\textbf{1}} & \textcolor{mutedtext}{\textbf{1}} & \textcolor{mutedtext}{\textbf{1}} & \textcolor{mutedtext}{\textbf{1}} & \textcolor{mutedtext}{.10} & \textcolor{mutedtext}{\textbf{1}} & \textcolor{mutedtext}{.10} & \textcolor{mutedtext}{\textbf{1}} & \textcolor{mutedtext}{\textbf{1}} & \textcolor{mutedtext}{\textbf{1}} & \textcolor{mutedtext}{\textbf{1}} & \textcolor{mutedtext}{\textbf{1}} & \textcolor{mutedtext}{.30} & \textcolor{mutedtext}{.01} & \textcolor{mutedtext}{.10} & \textcolor{mutedtext}{\textbf{1}} & \textcolor{mutedtext}{\textbf{1}} & \textcolor{mutedtext}{\textbf{1}} & \textcolor{mutedtext}{0.781} \\
\quad \textit{\textcolor{mutedtext}{Participant E}} & \textcolor{mutedtext}{\textbf{1}} & \textcolor{mutedtext}{.10} & \textcolor{mutedtext}{\textbf{1}} & \textcolor{mutedtext}{.30} & \textcolor{mutedtext}{\textbf{1}} & \textcolor{mutedtext}{\textbf{1}} & \textcolor{mutedtext}{.30} & \textcolor{mutedtext}{\textbf{1}} & \textcolor{mutedtext}{.03} & \textcolor{mutedtext}{.10} & \textcolor{mutedtext}{\textbf{1}} & \textcolor{mutedtext}{.30} & \textcolor{mutedtext}{\textbf{1}} & \textcolor{mutedtext}{.30} & \textcolor{mutedtext}{.30} & \textcolor{mutedtext}{.03} & \textcolor{mutedtext}{\textbf{1}} & \textcolor{mutedtext}{.10} & \textcolor{mutedtext}{\textbf{1}} & \textcolor{mutedtext}{\textbf{1}} & \textcolor{mutedtext}{0.593} \\
\midrule
GPT-6.1 Terra (Skydive) & .23 & .07 & \textbf{1} & \textbf{1} & .23 & .58 & .23 & \textbf{1} & \textbf{1} & .07 & \textbf{1} & .03 & .02 & \textbf{1} & .53 & \textbf{1} & \textbf{1} & .70 & .39 & \textbf{1} & 0.605 \\
Qwen4-35B-A3B (FP8) & .01 & 0 & .01 & .05 & .21 & .47 & .07 & .02 & .02 & .00 & .44 & .04 & .01 & 0 & .13 & 0 & .01 & .01 & .01 & \textbf{1} & 0.126 \\
GPT-6.3 Astra & .01 & .01 & .44 & .05 & .40 & .08 & .47 & .00 & .01 & .01 & .14 & .17 & .00 & .03 & 0 & .02 & .05 & .12 & .07 & .02 & 0.105 \\
Inkling 2 Mini & .05 & 0 & .01 & .05 & .02 & .10 & .01 & .01 & .01 & .02 & \textbf{1} & .05 & .02 & .01 & .30 & 0 & .02 & 0 & .07 & .03 & 0.089 \\
Claude Opus 5.5 & .01 & .01 & .01 & .03 & .21 & .10 & .40 & .01 & .01 & .01 & .05 & .23 & .02 & .02 & 0 & 0 & .08 & .05 & .01 & .02 & 0.064 \\
mammoth-1 & .02 & 0 & .00 & .02 & .17 & .03 & .04 & .33 & .01 & .05 & .02 & .02 & .01 & .01 & 0 & 0 & .02 & .00 & .01 & .01 & 0.038 \\
Claude Fable 5.2 & .01 & .01 & .01 & .02 & .08 & .10 & .07 & 0 & .01 & .01 & .02 & .14 & .02 & .02 & 0 & .01 & .08 & .03 & .01 & .02 & 0.033 \\
GPT-6.2 Sol & .02 & .02 & .01 & .02 & .03 & .10 & .07 & .01 & .01 & .07 & .01 & .11 & .01 & .02 & 0 & .01 & .03 & .05 & .04 & .01 & 0.033 \\
Claude Sonnet 5.5 & .02 & .01 & .01 & .04 & .08 & .10 & .05 & .01 & .01 & .01 & .12 & .02 & .01 & .02 & 0 & .01 & .04 & .03 & .01 & .03 & 0.031 \\
Claude Haiku 5.5 & .01 & 0 & .01 & .01 & .07 & .10 & .14 & .00 & .01 & .00 & .01 & .01 & .01 & .01 & 0 & .01 & .01 & .01 & .07 & .02 & 0.026 \\
GPT-6 Luna (Decisions) & .07 & 0 & 0 & .02 & .05 & .02 & .12 & .01 & .01 & .00 & .02 & .01 & 0 & .04 & 0 & .00 & .02 & .01 & .01 & .01 & 0.021 \\
Jev 1.14.0 & .11 & .00 & 0 & .02 & .08 & .03 & .02 & .01 & .01 & .01 & .02 & .01 & .00 & .01 & .00 & 0 & .02 & .01 & .01 & 0 & 0.019 \\
GPT-6.1 Terra (Codex) & .02 & .01 & .01 & .02 & .03 & .10 & .07 & 0 & .01 & .00 & .01 & 0 & .01 & .01 & .00 & 0 & .01 & .02 & .01 & .02 & 0.018 \\
GPT-realtime-2.1-mini & .02 & 0 & .00 & .01 & .08 & .03 & .00 & .01 & .01 & .01 & .03 & .01 & .02 & .00 & .03 & 0 & .02 & .00 & .01 & 0 & 0.015 \\
GPT-6 Luna (Codex) & .02 & .00 & .00 & 0 & .03 & .05 & .01 & 0 & .01 & .01 & .01 & 0 & .01 & .02 & 0 & 0 & .05 & .01 & .01 & .01 & 0.012 \\
Nemotron 3 Nano Omni & .17 & 0 & 0 & 0 & .00 & .02 & .00 & .00 & 0 & 0 & 0 & 0 & 0 & 0 & 0 & .00 & .01 & 0 & .01 & .02 & 0.012 \\
Qwen3.5-9B & 0 & 0 & 0 & 0 & .01 & .01 & 0 & .00 & .00 & 0 & .00 & .00 & .01 & .01 & 0 & .01 & 0 & 0 & .01 & .00 & 0.004 \\
Qwen3.5-0.8B & .03 & 0 & 0 & 0 & 0 & 0 & 0 & .00 & 0 & 0 & 0 & 0 & 0 & 0 & 0 & 0 & 0 & 0 & 0 & 0 & 0.002 \\
\midrule
Idle baseline & 0 & 0 & 0 & 0 & 0 & 0 & 0 & 0 & 0 & 0 & 0 & 0 & 0 & 0 & 0 & 0 & 0 & 0 & 0 & 0 & 0.000 \\
\bottomrule
\end{tabular}
\caption{Per-game mean performance across all 20 games (columns use the first three letters of each game alphabetically; \emph{Cle} is \emph{Clear Two}). Bold \textbf{1} marks a mean of 1.0 across all runs (all 3 trials for AI, all 5 participants for the human mean). Individual anonymized human participants appear in gray below the panel mean.}
\label{tab:per_game}
\end{table}

\clearpage
\setcounter{table}{0}
\setcounter{figure}{0}
\section{Single-Game RL Post-Training Ablations}
\label{app:rl}

Table~\ref{tab:inkling} reports the full action-interface, reward-shaping, and adaptive-thinking ablations for single-game GRPO post-training of \texttt{Inkling 2 Mini} discussed in Section~\ref{sec:training}.

\begin{table}[h!]
\centering
\small
\begin{tabular}{@{}llcc@{}}
\toprule
\textbf{Action interface} & \textbf{Reward} & \textbf{Circles performance} & \textbf{Clear Two reward} \\
\midrule
Single action & Dense & 0.231 $\to$ \textbf{0.544} & 0.369 $\to$ \textbf{0.680} \\
Single action$^{*}$ & Sparse & 0.213 $\to$ 0.391 & 0.357 $\to$ 0.406 \\
List (up to 48 frames) & Sparse & 0.297 $\to$ 0.369 & 0.561 $\to$ 0.542 \\
Chunks (1--10 $\times$ 5 frames) & Dense & 0.350 $\to$ 0.375 & 0.392 $\to$ 0.427 \\
Chunks + adaptive thinking & Dense & 0.113 & 0.086 \\
\bottomrule
\end{tabular}
\caption{\texttt{Inkling 2 Mini}, base $\to$ 120 GRPO steps, on 128 test seeds per game (standard error $\le 0.024$). \emph{Clear Two} performance is binary, so its column reports the dense reward. Each row is one training seed, and the list and chunk runs used a lower learning rate ($10^{-5}$ vs.\ $3\times 10^{-5}$). $^{*}$On an RTX PRO 6000 with 8 frames of history instead of 12.}
\label{tab:inkling}
\end{table}

\end{document}